\documentclass[letterpaper,11pt,twocolumn]{article}
\usepackage[letterpaper,textwidth=7in,textheight=9in,centering]{geometry}
\usepackage{amsmath,amssymb,booktabs,array,graphicx,xcolor,tikz,caption}
\usetikzlibrary{arrows.meta,calc}
\usepackage[numbers,square,sort&compress]{natbib}
\usepackage{hyperref}
\definecolor{ink}{HTML}{171717}
\definecolor{blue}{HTML}{3D628F}
\definecolor{sky}{HTML}{9DB9E1}
\definecolor{rose}{HTML}{A43D61}
\definecolor{blush}{HTML}{EC91A9}
\definecolor{grey}{HTML}{5E636B}
\definecolor{silver}{HTML}{B4B5B8}
\colorlet{accent}{blue}
\hypersetup{colorlinks=true,citecolor=blue,linkcolor=blue,urlcolor=blue,
pdftitle={CellRUA: A shared runtime for industrial robot-use agents},pdfauthor={Fan Mo, Yichen Jiang, Tian Lyu}}
\newcommand{\arx}[1]{\href{https://arxiv.org/abs/#1}{arXiv:#1}}

\newcommand{\ind}{\mathbf{1}}

\makeatletter
\renewcommand{\normalsize}{%
  \@setfontsize\normalsize{10}{12}%
  \abovedisplayskip 6pt \belowdisplayskip 6pt
  \abovedisplayshortskip 3pt \belowdisplayshortskip 4pt
  \let\@listi\@listI}
\normalsize
\renewcommand{\section}{\@startsection{section}{1}{\z@}{-2.2ex plus -.4ex minus -.2ex}{.9ex plus .2ex}{\large\bfseries}}
\renewcommand{\subsection}{\@startsection{subsection}{2}{\z@}{-1.6ex plus -.3ex minus -.2ex}{.6ex plus .2ex}{\normalsize\bfseries}}
\makeatother
\title{CellRUA: A shared runtime for industrial robot-use agents}
\author{Fan Mo, Yichen Jiang, Tian Lyu}
\date{}
\begin{document}
\twocolumn[{%
\begin{center}
{\LARGE\bfseries CellRUA: A shared runtime for industrial robot-use agents\par}
\vspace{1em}
{\large Fan Mo, Yichen Jiang, and Tian Lyu\par}
\end{center}
\vspace{.7em}
\noindent\begin{minipage}[t]{\columnwidth}
\vspace{0pt}
\centerline{\large\bfseries Abstract}
\vspace{.5em}
\itshape
When jobs share a robot, a fixture change or an extra sensor reading for one part can make another late. We present CellRUA, a shared runtime that coordinates dispatch, optional sensing and operation-specific report acceptance after order release. On 144 boards with verified orders in a three-arm MuJoCo line, replacing earliest-due-date dispatch with rollout at a fixed calibration trigger increased on-time deliveries from 1,215 to 1,250 of 1,728 parts. With rollout fixed, a queue-aware trigger requested 39 fewer calibrations at the same total delivery count. Relative to the earliest-due-date baseline, the combined policy yielded 61 more on-time parts in one product family and 26 fewer in the other. Starting from images of 60 overlapping boards, it delivered 396 of 720 parts on time versus 379 for the baseline. Targeted checks address report matching and offline qualification of one stroke parameter. The results support coordination in this simulated line, not hard real-time scheduling, autonomous skill evolution or physical safety.
\end{minipage}\hfill
\begin{minipage}[t]{\columnwidth}
\vspace{0pt}
\centering
\begin{tikzpicture}[x=1pt,y=1pt,>=Stealth,font=\small]
 \path[use as bounding box] (0,0) rectangle (234,158);
 \node[anchor=west,font=\bfseries] at (0,150) {(a) Two routes share station B};
 \node[anchor=west,text=blue] at (0,127) {Product X};
 \node[anchor=west,text=rose] at (0,106) {Product Y};
 \foreach \x/\lab in {70/A: Load,130/B: Press,195/C: Scan}
   \node[draw=blue,fill=sky!27,rounded corners=2pt,minimum width=51pt,font=\scriptsize] at (\x,127) {\lab};
 \foreach \x/\lab in {70/B: Load,130/C: Press,195/A: Scan}
   \node[draw=rose,fill=blush!24,rounded corners=2pt,minimum width=51pt,font=\scriptsize] at (\x,106) {\lab};
 \draw[->,blue] (96,127)--(103,127);
 \draw[->,blue] (156,127)--(168,127);
 \draw[->,rose] (96,106)--(103,106);
 \draw[->,rose] (156,106)--(168,106);
 \node[anchor=west,font=\bfseries] at (0,80) {(b) The dispatch choice reaches inspection};
 \node[anchor=west,text width=231pt,align=left] at (0,55)
  {\textbf{EDD:} B presses X04 first. Y07 reaches inspection with 0.404\,s for a 1.20\,s scan.};
 \node[anchor=west,text width=231pt,align=left] at (0,22)
  {\textbf{Rollout:} B loads Y06 and Y07 first. Y07 clears inspection and the last X part is on time.};
\end{tikzpicture}
\captionof{figure}{\textbf{Motivation.} A choice at a shared station changes downstream feasibility. Panel (b) is an illustrative pair from board 315 at the same 7\,mm trigger; it is not an estimate of the average effect.}
\label{fig:motivation}
\end{minipage}
\vspace{1.2em}
}]

\newcommand{\runtimefigure}{%
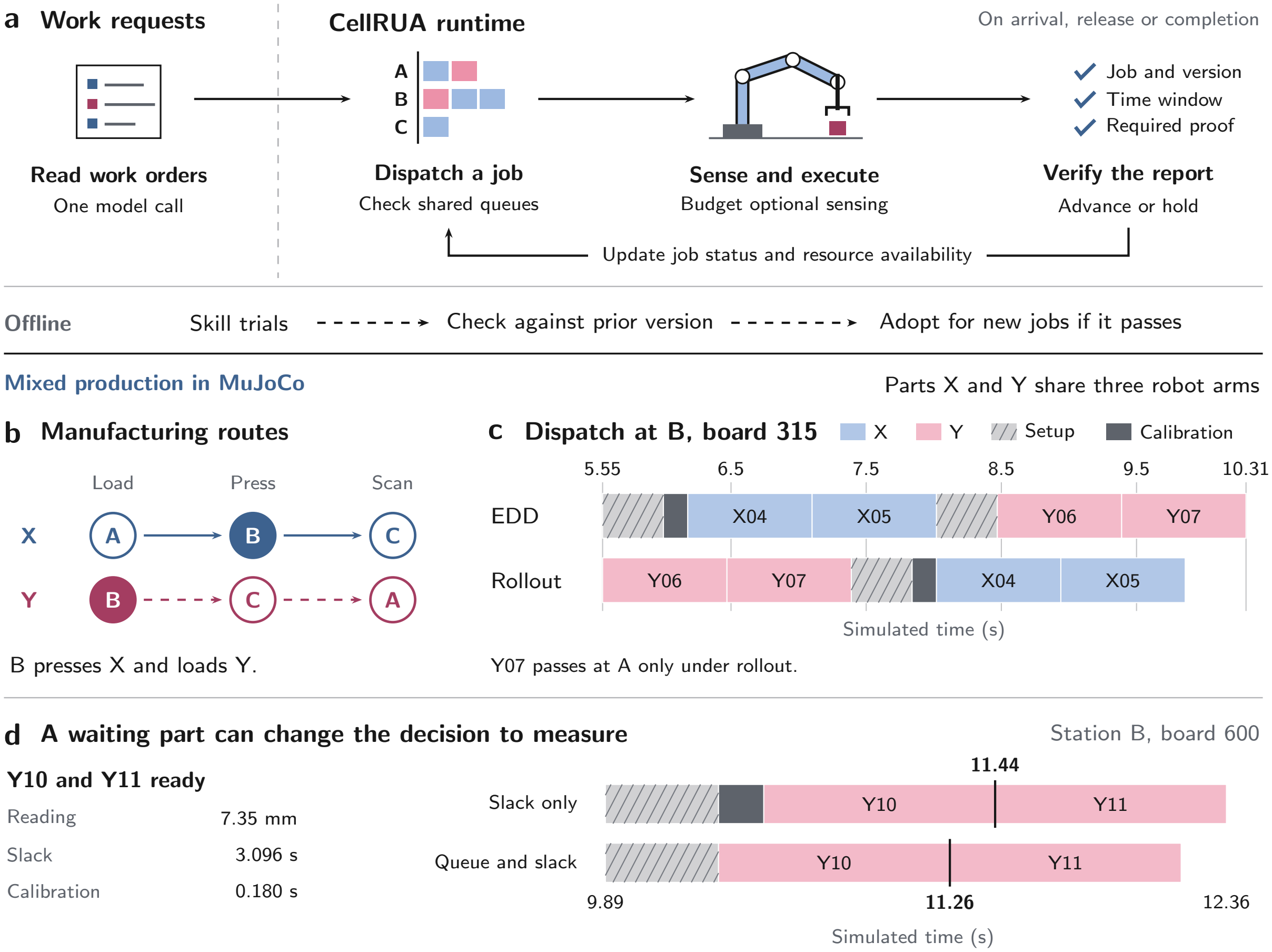
\begin{figure*}[t]
\centering
\begin{tikzpicture}[x=1pt,y=-1pt,line width=.6pt,draw=ink,text=ink,
every node/.style={inner sep=0pt,outer sep=0pt},>=Stealth]
\path[use as bounding box] (0,0) rectangle (450,342);
\node[anchor=west,text=ink,font=\sffamily\bfseries\fontsize{10.8}{11.8}\selectfont] at (0,7) {a};
\node[anchor=west,text=ink,font=\sffamily\bfseries\fontsize{8.6}{9.6}\selectfont] at (13,7.6) {Work requests};
\node[anchor=west,text=ink,font=\sffamily\bfseries\fontsize{8.6}{9.6}\selectfont] at (116,7.6) {CellRUA runtime};
\draw[silver,dashed,line width=.55pt] (98,1) -- (98,99);
\node[anchor=east,text=grey,font=\sffamily\fontsize{7.4}{8.4}\selectfont] at (449,7) {On arrival, release or completion};
\path[draw=ink,fill=white] (26,23) rectangle (56,49);
\path[fill=blue] (30,28) rectangle (33.4,31.4);
\draw[grey,line width=1pt] (36,30) -- (50,30);
\node[anchor=center,text=ink,font=\sffamily\bfseries\fontsize{7.5}{8.5}\selectfont] at (142,25) {A};
\path[fill=sky] (150,21.5) rectangle (159,28.5);
\path[fill=blush] (160,21.5) rectangle (169,28.5);
\path[fill=rose] (30,35) rectangle (33.4,38.4);
\draw[grey,line width=1pt] (36,37) -- (54,37);
\node[anchor=center,text=ink,font=\sffamily\bfseries\fontsize{7.5}{8.5}\selectfont] at (142,35) {B};
\path[fill=blush] (150,31.5) rectangle (159,38.5);
\path[fill=sky] (160,31.5) rectangle (169,38.5);
\path[fill=sky] (170,31.5) rectangle (179,38.5);
\path[fill=blue] (30,42) rectangle (33.4,45.4);
\draw[grey,line width=1pt] (36,44) -- (47,44);
\node[anchor=center,text=ink,font=\sffamily\bfseries\fontsize{7.5}{8.5}\selectfont] at (142,45) {C};
\path[fill=sky] (150,41.5) rectangle (159,48.5);
\draw[ink,line width=.75pt] (148,18) -- (148,51);
\draw[-{Stealth[length=3.6pt]},line width=.8pt,ink] (68,35) -- (124,35);
\draw[-{Stealth[length=3.6pt]},line width=.8pt,ink] (191,35) -- (247,35);
\draw[-{Stealth[length=3.6pt]},line width=.8pt,ink] (312,35) -- (367,35);
\draw[grey,line width=.7pt] (252,49) -- (307,49);
\path[fill=grey] (257,44) rectangle (271,49);
\draw[ink,line width=5pt,line join=round] (264,44) -- (264,27) -- (282,21) -- (298,29);
\draw[sky,line width=3.3pt,line join=round] (264,44) -- (264,27) -- (282,21) -- (298,29);
\path[draw=ink,fill=white] (264,27) circle (2.5pt);
\path[draw=ink,fill=white] (282,21) circle (2.5pt);
\path[draw=ink,fill=white] (298,29) circle (2.5pt);
\draw[ink,line width=1.5pt] (298,26) -- (298,39);
\draw[ink,line width=1pt] (294,41) -- (294,38) -- (302,38) -- (302,41);
\path[fill=rose] (295,43) rectangle (301,48);
\draw[blue,line width=1.3pt] (383,25) -- (385,27.5) -- (390,22.5);
\node[anchor=west,text=ink,font=\sffamily\fontsize{7.3}{8.3}\selectfont] at (394,25) {Job and version};
\draw[blue,line width=1.3pt] (383,35) -- (385,37.5) -- (390,32.5);
\node[anchor=west,text=ink,font=\sffamily\fontsize{7.3}{8.3}\selectfont] at (394,35) {Time window};
\draw[blue,line width=1.3pt] (383,45) -- (385,47.5) -- (390,42.5);
\node[anchor=west,text=ink,font=\sffamily\fontsize{7.3}{8.3}\selectfont] at (394,45) {Required proof};
\node[anchor=center,text=ink,font=\sffamily\bfseries\fontsize{8.1}{9.1}\selectfont] at (41,62) {Read work orders};
\node[anchor=center,text=ink,font=\sffamily\fontsize{7.5}{8.5}\selectfont] at (41,73) {One model call};
\node[anchor=center,text=ink,font=\sffamily\bfseries\fontsize{8.1}{9.1}\selectfont] at (159,62) {Dispatch a job};
\node[anchor=center,text=ink,font=\sffamily\fontsize{7.5}{8.5}\selectfont] at (159,73) {Check shared queues};
\node[anchor=center,text=ink,font=\sffamily\bfseries\fontsize{8.1}{9.1}\selectfont] at (279,62) {Sense and execute};
\node[anchor=center,text=ink,font=\sffamily\fontsize{7.5}{8.5}\selectfont] at (279,73) {Budget optional sensing};
\node[anchor=center,text=ink,font=\sffamily\bfseries\fontsize{8.1}{9.1}\selectfont] at (402,62) {Verify the report};
\node[anchor=center,text=ink,font=\sffamily\fontsize{7.5}{8.5}\selectfont] at (402,73) {Advance or hold};
\draw[-{Stealth[length=3.6pt]},line width=.8pt,ink] (402,81) -- (402,91) -- (159,91) -- (159,81);
\node[anchor=center,text=ink,fill=white,inner xsep=5pt,font=\sffamily\fontsize{7.5}{8.5}\selectfont] at (280,91) {Update job status and resource availability};
\draw[silver,line width=.45pt] (0,102) -- (450,102);
\node[anchor=west,text=grey,font=\sffamily\bfseries\fontsize{7.6}{8.6}\selectfont] at (0,115) {Offline};
\node[anchor=center,text=ink,font=\sffamily\fontsize{7.6}{8.6}\selectfont] at (84,115) {Skill trials};
\node[anchor=center,text=ink,font=\sffamily\fontsize{7.6}{8.6}\selectfont] at (206,115) {Check against prior version};
\node[anchor=center,text=ink,font=\sffamily\fontsize{7.6}{8.6}\selectfont] at (367,115) {Adopt for new jobs if it passes};
\draw[-{Stealth[length=3.6pt]},line width=.8pt,ink,dashed] (112,115) -- (152,115);
\draw[-{Stealth[length=3.6pt]},line width=.8pt,ink,dashed] (260,115) -- (305,115);
\draw[ink,line width=.65pt] (0,126) -- (450,126);
\node[anchor=west,text=blue,font=\sffamily\bfseries\fontsize{7.8}{9}\selectfont] at (0,137) {Mixed production in MuJoCo};
\node[anchor=east,text=ink,font=\sffamily\fontsize{7.6}{8.5}\selectfont] at (449,137) {Parts X and Y share three robot arms};
\begin{scope}[yshift=-16pt]
\node[anchor=west,text=ink,font=\sffamily\bfseries\fontsize{10.8}{11.8}\selectfont] at (0,138) {b};
\node[anchor=west,text=ink,font=\sffamily\bfseries\fontsize{8.6}{9.6}\selectfont] at (13,138.6) {Manufacturing routes};
\node[anchor=west,text=ink,font=\sffamily\bfseries\fontsize{10.8}{11.8}\selectfont] at (173,138) {c};
\node[anchor=west,text=ink,font=\sffamily\bfseries\fontsize{8.6}{9.6}\selectfont] at (186,138.6) {Dispatch at B, board 315};
\node[anchor=center,text=grey,font=\sffamily\fontsize{7.5}{8.5}\selectfont] at (39,156) {Load};
\node[anchor=center,text=grey,font=\sffamily\fontsize{7.5}{8.5}\selectfont] at (89,156) {Press};
\node[anchor=center,text=grey,font=\sffamily\fontsize{7.5}{8.5}\selectfont] at (139,156) {Scan};
\node[anchor=west,text=blue,font=\sffamily\bfseries\fontsize{8.3}{9.3}\selectfont] at (6,175) {X};
\path[draw=blue,line width=.9pt,fill=white] (39,175) circle (8pt);
\node[anchor=center,text=blue,font=\sffamily\bfseries\fontsize{8.1}{9.1}\selectfont] at (39,175) {A};
\draw[-{Stealth[length=3.6pt]},line width=.8pt,ink,blue] (50,175) -- (78,175);
\path[draw=blue,line width=.9pt,fill=blue] (89,175) circle (8pt);
\node[anchor=center,text=white,font=\sffamily\bfseries\fontsize{8.1}{9.1}\selectfont] at (89,175) {B};
\draw[-{Stealth[length=3.6pt]},line width=.8pt,ink,blue] (100,175) -- (128,175);
\path[draw=blue,line width=.9pt,fill=white] (139,175) circle (8pt);
\node[anchor=center,text=blue,font=\sffamily\bfseries\fontsize{8.1}{9.1}\selectfont] at (139,175) {C};
\node[anchor=west,text=rose,font=\sffamily\bfseries\fontsize{8.3}{9.3}\selectfont] at (6,198) {Y};
\path[draw=rose,line width=.9pt,fill=rose] (39,198) circle (8pt);
\node[anchor=center,text=white,font=\sffamily\bfseries\fontsize{8.1}{9.1}\selectfont] at (39,198) {B};
\draw[-{Stealth[length=3.6pt]},line width=.8pt,ink,rose,dashed] (50,198) -- (78,198);
\path[draw=rose,line width=.9pt,fill=white] (89,198) circle (8pt);
\node[anchor=center,text=rose,font=\sffamily\bfseries\fontsize{8.1}{9.1}\selectfont] at (89,198) {C};
\draw[-{Stealth[length=3.6pt]},line width=.8pt,ink,rose,dashed] (100,198) -- (128,198);
\path[draw=rose,line width=.9pt,fill=white] (139,198) circle (8pt);
\node[anchor=center,text=rose,font=\sffamily\bfseries\fontsize{8.1}{9.1}\selectfont] at (139,198) {A};
\node[anchor=west,text=ink,font=\sffamily\fontsize{7.6}{8.6}\selectfont] at (2,222) {B presses X and loads Y.};
\path[fill=sky!80] (299,135) rectangle (308,141);
\node[anchor=west,text=ink,font=\sffamily\fontsize{7.2}{8.2}\selectfont] at (311,138) {X};
\path[fill=blush!63] (326,135) rectangle (335,141);
\node[anchor=west,text=ink,font=\sffamily\fontsize{7.2}{8.2}\selectfont] at (338,138) {Y};
\path[fill=silver!62] (353,135) rectangle (362,141);
\node[anchor=west,text=ink,font=\sffamily\fontsize{7.2}{8.2}\selectfont] at (365,138) {Setup};
\draw[grey!85,line width=.4pt] (355,135) -- (353,138.846);
\draw[grey!85,line width=.4pt] (359,135) -- (355.88,141);
\draw[grey!85,line width=.4pt] (362,136.923) -- (359.88,141);
\path[fill=grey] (394,135) rectangle (403,141);
\node[anchor=west,text=ink,font=\sffamily\fontsize{7.2}{8.2}\selectfont] at (406,138) {Calibration};
\draw[silver!80,line width=.4pt] (214,156) -- (214,202);
\node[anchor=center,text=ink,font=\sffamily\fontsize{7.1}{8.1}\selectfont] at (214,151) {5.55};
\draw[silver!80,line width=.4pt] (259.903,156) -- (259.903,202);
\node[anchor=center,text=ink,font=\sffamily\fontsize{7.1}{8.1}\selectfont] at (259.903,151) {6.5};
\draw[silver!80,line width=.4pt] (308.223,156) -- (308.223,202);
\node[anchor=center,text=ink,font=\sffamily\fontsize{7.1}{8.1}\selectfont] at (308.223,151) {7.5};
\draw[silver!80,line width=.4pt] (356.542,156) -- (356.542,202);
\node[anchor=center,text=ink,font=\sffamily\fontsize{7.1}{8.1}\selectfont] at (356.542,151) {8.5};
\draw[silver!80,line width=.4pt] (404.861,156) -- (404.861,202);
\node[anchor=center,text=ink,font=\sffamily\fontsize{7.1}{8.1}\selectfont] at (404.861,151) {9.5};
\draw[silver!80,line width=.4pt] (444,156) -- (444,202);
\node[anchor=center,text=ink,font=\sffamily\fontsize{7.1}{8.1}\selectfont] at (444,151) {10.31};
\node[anchor=west,text=ink,font=\sffamily\fontsize{7.6}{8.6}\selectfont] at (174,168) {EDD};
\path[fill=silver!62,draw=white,line width=.38pt] (214,160) rectangle (235.744,176);
\path[fill=grey,draw=white,line width=.38pt] (235.744,160) rectangle (244.441,176);
\path[fill=sky!80,draw=white,line width=.38pt] (244.441,160) rectangle (288.895,176);
\draw[grey!85,line width=.4pt] (216,160) -- (214,163.846);
\draw[grey!85,line width=.4pt] (220,160) -- (214,171.538);
\draw[grey!85,line width=.4pt] (224,160) -- (215.68,176);
\draw[grey!85,line width=.4pt] (228,160) -- (219.68,176);
\draw[grey!85,line width=.4pt] (232,160) -- (223.68,176);
\draw[grey!85,line width=.4pt] (235.744,160.493) -- (227.68,176);
\draw[grey!85,line width=.4pt] (235.744,168.185) -- (231.68,176);
\node[anchor=center,text=ink,font=\sffamily\fontsize{7.2}{8.2}\selectfont] at (266.668,168) {X04};
\path[fill=sky!80,draw=white,line width=.38pt] (288.895,160) rectangle (333.349,176);
\node[anchor=center,text=ink,font=\sffamily\fontsize{7.2}{8.2}\selectfont] at (311.122,168) {X05};
\path[fill=silver!62,draw=white,line width=.38pt] (333.349,160) rectangle (355.092,176);
\path[fill=blush!63,draw=white,line width=.38pt] (355.092,160) rectangle (399.546,176);
\draw[grey!85,line width=.4pt] (335.349,160) -- (333.349,163.846);
\draw[grey!85,line width=.4pt] (339.349,160) -- (333.349,171.538);
\draw[grey!85,line width=.4pt] (343.349,160) -- (335.029,176);
\draw[grey!85,line width=.4pt] (347.349,160) -- (339.029,176);
\draw[grey!85,line width=.4pt] (351.349,160) -- (343.029,176);
\draw[grey!85,line width=.4pt] (355.092,160.493) -- (347.029,176);
\draw[grey!85,line width=.4pt] (355.092,168.185) -- (351.029,176);
\node[anchor=center,text=ink,font=\sffamily\fontsize{7.2}{8.2}\selectfont] at (377.319,168) {Y06};
\path[fill=blush!63,draw=white,line width=.38pt] (399.546,160) rectangle (444,176);
\node[anchor=center,text=ink,font=\sffamily\fontsize{7.2}{8.2}\selectfont] at (421.773,168) {Y07};
\node[anchor=west,text=ink,font=\sffamily\fontsize{7.6}{8.6}\selectfont] at (174,191) {Rollout};
\path[fill=blush!63,draw=white,line width=.38pt] (214,183) rectangle (258.454,199);
\node[anchor=center,text=ink,font=\sffamily\fontsize{7.2}{8.2}\selectfont] at (236.227,191) {Y06};
\path[fill=blush!63,draw=white,line width=.38pt] (258.454,183) rectangle (302.908,199);
\node[anchor=center,text=ink,font=\sffamily\fontsize{7.2}{8.2}\selectfont] at (280.681,191) {Y07};
\path[fill=silver!62,draw=white,line width=.38pt] (302.908,183) rectangle (324.651,199);
\path[fill=grey,draw=white,line width=.38pt] (324.651,183) rectangle (333.349,199);
\path[fill=sky!80,draw=white,line width=.38pt] (333.349,183) rectangle (377.803,199);
\draw[grey!85,line width=.4pt] (304.908,183) -- (302.908,186.846);
\draw[grey!85,line width=.4pt] (308.908,183) -- (302.908,194.538);
\draw[grey!85,line width=.4pt] (312.908,183) -- (304.588,199);
\draw[grey!85,line width=.4pt] (316.908,183) -- (308.588,199);
\draw[grey!85,line width=.4pt] (320.908,183) -- (312.588,199);
\draw[grey!85,line width=.4pt] (324.651,183.493) -- (316.588,199);
\draw[grey!85,line width=.4pt] (324.651,191.185) -- (320.588,199);
\node[anchor=center,text=ink,font=\sffamily\fontsize{7.2}{8.2}\selectfont] at (355.576,191) {X04};
\path[fill=sky!80,draw=white,line width=.38pt] (377.803,183) rectangle (422.256,199);
\node[anchor=center,text=ink,font=\sffamily\fontsize{7.2}{8.2}\selectfont] at (400.029,191) {X05};
\node[anchor=center,text=grey,font=\sffamily\fontsize{7.3}{8.3}\selectfont] at (329,209) {Simulated time (s)};
\node[anchor=west,text=ink,font=\sffamily\fontsize{7.5}{8.5}\selectfont] at (174,222) {Y07 passes at A only under rollout.};
\draw[silver,line width=.45pt] (0,233) -- (450,233);
\node[anchor=west,text=ink,font=\sffamily\bfseries\fontsize{10.8}{11.8}\selectfont] at (0,246) {d};
\node[anchor=west,text=ink,font=\sffamily\bfseries\fontsize{8.6}{9.6}\selectfont] at (13,246.6) {A waiting part can change the decision to measure};
\node[anchor=east,text=grey,font=\sffamily\fontsize{7.6}{8.6}\selectfont] at (449,246) {Station B, board 600};
\node[anchor=west,text=ink,font=\sffamily\bfseries\fontsize{7.8}{8.8}\selectfont] at (1,263) {Y10 and Y11 ready};
\node[anchor=west,text=grey,font=\sffamily\fontsize{7.5}{8.5}\selectfont] at (1,276) {Reading};
\node[anchor=west,text=grey,font=\sffamily\fontsize{7.5}{8.5}\selectfont] at (1,289) {Slack};
\node[anchor=west,text=grey,font=\sffamily\fontsize{7.5}{8.5}\selectfont] at (1,302) {Calibration};
\node[anchor=east,text=ink,font=\sffamily\fontsize{7.5}{8.5}\selectfont] at (105,276) {7.35 mm};
\node[anchor=east,text=ink,font=\sffamily\fontsize{7.5}{8.5}\selectfont] at (105,289) {3.096 s};
\node[anchor=east,text=ink,font=\sffamily\fontsize{7.5}{8.5}\selectfont] at (105,302) {0.180 s};
\node[anchor=east,text=ink,font=\sffamily\fontsize{7.5}{8.5}\selectfont] at (205,271) {Slack only};
\path[fill=silver!62,draw=white,line width=.38pt] (215,264) rectangle (255.445,278);
\path[fill=grey,draw=white,line width=.38pt] (255.445,264) rectangle (271.623,278);
\path[fill=blush!63,draw=white,line width=.38pt] (271.623,264) rectangle (354.312,278);
\draw[grey!85,line width=.4pt] (217,264) -- (215,267.846);
\draw[grey!85,line width=.4pt] (221,264) -- (215,275.538);
\draw[grey!85,line width=.4pt] (225,264) -- (217.72,278);
\draw[grey!85,line width=.4pt] (229,264) -- (221.72,278);
\draw[grey!85,line width=.4pt] (233,264) -- (225.72,278);
\draw[grey!85,line width=.4pt] (237,264) -- (229.72,278);
\draw[grey!85,line width=.4pt] (241,264) -- (233.72,278);
\draw[grey!85,line width=.4pt] (245,264) -- (237.72,278);
\draw[grey!85,line width=.4pt] (249,264) -- (241.72,278);
\draw[grey!85,line width=.4pt] (253,264) -- (245.72,278);
\draw[grey!85,line width=.4pt] (255.445,266.99) -- (249.72,278);
\draw[grey!85,line width=.4pt] (255.445,274.682) -- (253.72,278);
\node[anchor=center,text=ink,font=\sffamily\fontsize{7.2}{8.2}\selectfont] at (312.968,271) {Y10};
\path[fill=blush!63,draw=white,line width=.38pt] (354.312,264) rectangle (437,278);
\node[anchor=center,text=ink,font=\sffamily\fontsize{7.2}{8.2}\selectfont] at (395.656,271) {Y11};
\draw[ink,line width=.8pt] (354.312,262.5) -- (354.312,279.5);
\node[anchor=center,text=ink,font=\sffamily\bfseries\fontsize{7.35}{8.35}\selectfont] at (354.312,257) {11.44};
\node[anchor=east,text=ink,font=\sffamily\fontsize{7.5}{8.5}\selectfont] at (205,292) {Queue and slack};
\path[fill=silver!62,draw=white,line width=.38pt] (215,285) rectangle (255.445,299);
\path[fill=blush!63,draw=white,line width=.38pt] (255.445,285) rectangle (338.134,299);
\draw[grey!85,line width=.4pt] (217,285) -- (215,288.846);
\draw[grey!85,line width=.4pt] (221,285) -- (215,296.538);
\draw[grey!85,line width=.4pt] (225,285) -- (217.72,299);
\draw[grey!85,line width=.4pt] (229,285) -- (221.72,299);
\draw[grey!85,line width=.4pt] (233,285) -- (225.72,299);
\draw[grey!85,line width=.4pt] (237,285) -- (229.72,299);
\draw[grey!85,line width=.4pt] (241,285) -- (233.72,299);
\draw[grey!85,line width=.4pt] (245,285) -- (237.72,299);
\draw[grey!85,line width=.4pt] (249,285) -- (241.72,299);
\draw[grey!85,line width=.4pt] (253,285) -- (245.72,299);
\draw[grey!85,line width=.4pt] (255.445,287.99) -- (249.72,299);
\draw[grey!85,line width=.4pt] (255.445,295.682) -- (253.72,299);
\node[anchor=center,text=ink,font=\sffamily\fontsize{7.2}{8.2}\selectfont] at (296.789,292) {Y10};
\path[fill=blush!63,draw=white,line width=.38pt] (338.134,285) rectangle (420.822,299);
\node[anchor=center,text=ink,font=\sffamily\fontsize{7.2}{8.2}\selectfont] at (379.478,292) {Y11};
\draw[ink,line width=.8pt] (338.134,283.5) -- (338.134,300.5);
\node[anchor=center,text=ink,font=\sffamily\bfseries\fontsize{7.35}{8.35}\selectfont] at (338.134,306) {11.26};
\node[anchor=center,text=grey,font=\sffamily\fontsize{7.4}{8.4}\selectfont] at (325,319) {Simulated time (s)};
\node[anchor=center,text=ink,font=\sffamily\fontsize{7.3}{8.3}\selectfont] at (215,306) {9.89};
\node[anchor=center,text=ink,font=\sffamily\fontsize{7.3}{8.3}\selectfont] at (437,306) {12.36};
\end{scope}
\end{tikzpicture}
\caption{\textbf{Industrial job execution and its use on a mixed production line.}
\textbf{a}, One model call supplies the jobs. The runtime updates the queues after each completion. New skill versions apply only to future jobs.
\textbf{b}, In the MuJoCo case study, filled circles mark station B on both routes.
\textbf{c}, The first four jobs at B after two schedules diverge on board 315. Both use a 7\,mm trigger. EDD denotes earliest due date.
\textbf{d}, On a separate board, both runs have the same two jobs and reading. Only the lower controller uses the queue to decide whether to calibrate. Black marks show when Y11 starts. Hatching denotes setup and dark grey denotes calibration in both timelines.}
\label{fig:arch}
\end{figure*}}
\section{Introduction}\label{sec:intro}
In a mixed-production workcell, serving one part determines when other parts can use the same station. A fixture change consumes time, and an extra sensor reading can help the current part while making a waiting part late. Figure~\ref{fig:motivation} shows a case in which serving the earlier-due part first leaves another part too little time for its final scan. Completion also depends on whether the evidence belongs to the pending operation. These decisions depend on the state of the cell after orders have been released.

A robot-use agent (RUA) can select a skill \citep{ahn}, write a policy \citep{liang} or issue low-level actions \citep{amp}. CellRUA studies the complementary problem of coordinating released work. In the evaluated system the model reads orders; the shared runtime uses station state and deadlines to dispatch operations, decide whether to acquire another view, and check reports before parts advance (Fig.~\ref{fig:arch}).

Our contributions are:
\begin{itemize}\setlength{\itemsep}{0pt}\setlength{\parsep}{0pt}
\item A shared operation record that links station dispatch, optional sensing and the acceptance of a report for the pending operation.
\item A controlled mixed-production evaluation that separates rollout dispatch from queue-aware sensing and reports on-time output by part, complete order and product family.
\item Targeted checks of report matching on synthetic inputs and a held-out test of offline qualification for one stroke parameter.
\end{itemize}

\section{Related Work}\label{sec:related}
\paragraph{Agent execution and latency.}
Changing the command interface can affect performance \citep{lai}. We therefore keep the same interpreter and robot executor throughout. Table~\ref{tab:related} separates the capabilities that motivate our design from the components we actually use.

Fast-RUA reduces agent inference latency with concise reasoning and perception tools \citep{fast}. Staleness deadlines address how long a robot can continue following a plan while a model answer is pending \citep{iqbal}. CellRUA instead studies the allocation of station time after the order input is available; the production deadlines in this study do not include model inference.

\newcommand{\relatedtable}{%
\begin{center}
\captionof{table}{\textbf{What the runtime must decide after a program is issued.} Only the starred projects supply code. The remaining comparisons concern published designs.}
\label{tab:related}
\small\renewcommand{\arraystretch}{1.13}
\begin{tabular}{@{}>{\raggedright\arraybackslash}p{.253\linewidth}>{\raggedright\arraybackslash}p{.319\linewidth}>{\raggedright\arraybackslash}p{.366\linewidth}@{}}
\toprule
Prior work & Decision in the cited work & Corresponding decision in CellRUA\\
\midrule
PyRUA-Lean$^*$ \citep{si} & Execute local checks and retries within a program. & Select which released part can use a shared skill next.\\
Bayesian-RUA$^*$ \citep{wu} & Use beliefs about sensor errors and failures to guide action. & Use the time left and the queue to decide whether to take a second view.\\
Kinex \citep{gao} and ReSkill \citep{sun} & Coordinate execution in time or evaluate proposed skill revisions. & Bind a job to a revision and test how a new stroke affects both products.\\
WorldRUA \citep{world} and GAVEL \citep{wang} & Rehearse actions or predict their effects before execution. & Forecast when competing jobs will reach each station.\\
PLAMI \citep{pieri} and industrial agents \citep{gov} & Use feedback for recovery or check evidence against its context. & Decide whether a particular report can release the next operation.\\
\bottomrule
\end{tabular}
\end{center}}
\paragraph{Workcell scheduling and integration.}
Manufacturing systems have long separated orders, products and resources \citep{prosa}. Simulation has guided real-time dispatch \citep{kim}, and inspection results can determine a job's next destination \citep{zhu}. Industrial agents also invoke skills over OPC UA \citep{kohle}, check typed commands \citep{crew} and use digital twins to evaluate recovery plans \citep{twin}. RobotFleet combines language-driven task decomposition, centralized scheduling and execution across heterogeneous robots \citep{robotfleet}. CellRUA instead takes fixed routes after order release and studies whether to spend time on optional sensing when released operations compete for stations. The present experiments do not establish superiority over general fleet scheduling or dynamic job-shop optimization.

PyRUA-Lean and Bayesian-RUA are the closest implementation antecedents: we reuse the former's executor and the latter's depth-correction component. CellRUA ties dispatch, sensing and report acceptance to the same pending operation (Fig.~\ref{fig:arch}\textbf{a}). The verified-order comparisons hold the order input fixed to separate dispatch from sensing. These are component-level comparisons, not comparisons against the full upstream systems.
\section{Method}
\runtimefigure
\subsection{Overview}
Consider a station that can either press a part of product type X or
load a part of product type Y (Fig.~\ref{fig:arch}\textbf{b}).
Both product types require loading, pressing, and scanning, but they visit the stations in different orders. Choosing which part to serve at station B changes not only the wait at B, but also when each part can reach its next station. An optional calibration uses time on the same shared station. The runtime must therefore decide which ready operation to run, whether to spend time on another measurement, and whether the resulting report allows the part to advance. The order reader supplies product codes to the release tool. Released parts enter station queues as operation records. At each dispatch event, the runtime selects an operation and decides whether to spend slack on a second view; the executor then runs the bound skill. The completion report advances the part only if it matches the pending operation and passes the required check (Fig.~\ref{fig:arch}). Skill qualification happens offline and does not revise active jobs.

\subsection{Job and operation records}\label{sec:interface}
A job names a particular piece of work. On the line this is one part. In a pump inspection it would be one visit to one pump. The distinction matters whenever the same robot returns to an asset before a previous report arrives.

\paragraph{Request identity.}
The runtime tracks the next operation, ready time and deadline of each job. The application supplies the route, required resource and acceptance test. Dispatch binds the request to a skill version and a configuration \emph{epoch}. Switching B from pressing X to loading Y starts a new epoch. Switching back starts another, even if the software is unchanged.

A job can compete for a free resource once it is ready. Time left before the deadline limits optional sensing. A mandatory test must still pass, and its report must match the pending request.

For a physical installation we propose caching configuration checks. A check $j$ remains reusable only if it is current, its dependency list $D_j$ is complete and $D_j\cap\Delta_j=\varnothing$, where $\Delta_j$ lists fields changed since validation. A fixture replacement would require a new frame check. The simulation implements epochs and version checks. It uses predetermined routes and has no live device registry.

The simulator stores order and equipment records locally. Appendix~\ref{sec:integration} maps the corresponding interfaces for a possible factory installation without claiming conformity.

\newcommand{\factorydetails}{%
\begin{center}
\captionof{table}{\textbf{Factory interfaces and local checks.} Links identify the standards discussed. The right column gives design choices for deployment. Conformity has not been assessed.}
\label{tab:stand}
\small\renewcommand{\arraystretch}{1.16}
\begin{tabular}{@{}>{\raggedright\arraybackslash}p{.287\linewidth}>{\raggedright\arraybackslash}p{.273\linewidth}>{\raggedright\arraybackslash}p{.38\linewidth}@{}}
\toprule
Published reference & Information or scope & Local check\\
\midrule
\href{https://webstore.iec.ch/en/publication/75127}{IEC 62264-2:2026} & Business and manufacturing operations, levels 4 and 3 & Bind order and test references to the recipe. Reject a revision mismatch.\\
\href{https://webstore.iec.ch/en/publication/65628}{IEC 63278-1:2023} and \href{https://webstore.iec.ch/en/publication/83593}{IEC 63278-4:2026} & Asset Administration Shell structure and applications & Resolve tool identity and capability data. Recheck the installed configuration.\\
\href{https://reference.opcfoundation.org/specs/OPC-40010-1}{OPC 40010-1 v1.02} & OPC UA representation of a motion device system & Read device and controller identity. Invalidate bindings on replacement.\\
\href{https://www.iso.org/standard/73933.html}{ISO 10218-1:2025} and \href{https://www.iso.org/standard/73934.html}{ISO 10218-2:2025} & Industrial robot and application integration, respectively & Separate robot limits from cell-level safeguards. Test veto and restart paths.\\
\bottomrule
\end{tabular}
\end{center}
\noindent A plant using the 2013 edition of IEC 62264-2 would need to map test identifiers and units to the 2026 operations test model. An unresolved test would keep the order on hold. We use RAMI 4.0 as historical context. The IEC lists \href{https://webstore.iec.ch/en/publication/30082}{IEC PAS 63088:2017} as withdrawn.}

\paragraph{Workpiece error model.}
Even a correct handoff can leave a part slightly off centre. In the simulation, the fixture offset $\delta_k$ at operation $k$ includes a fraction of the preceding tool error,
\begin{equation}
 \delta_k=u_k+0.65 e_{k-1},\quad e_0=0,\quad u_k\sim U[-7,7]\,\mathrm{mm}.
 \label{eq:carry}
\end{equation}
Here $e_{k-1}$ is the signed terminal error relative to the previous fixture. The carrier transfers a fraction of this error to the next fixture. Only the simulator has access to the true offset. The policy sees a noisy reading and the time left on the part record.
\subsection{Dispatch and sensing under a deadline}\label{sec:rule}
A faster model \citep{fast} shortens the wait for a proposed action. A station can still change state before the action arrives \citep{iqbal}. We run dispatch locally at each arrival, transfer and completion. The controller processes simultaneous completions together, then visits idle stations in order A, B, C.

\paragraph{Time available for measurement.}
Part $i$ is ready for operation $k$ at time $t$ and due at $D_i$. Setup takes $s_i$. Motion takes $m=(0.92,0.92,1.20)$\,s for loading, pressing and scanning, respectively, with $h=0.14$\,s per transfer. The slack $L_i$ determines how many 0.18\,s calibration intervals $b_i$ can fit.
\begin{equation}
 L_i=D_i-t-s_i-\sum_{\ell=k}^{3}m_\ell-(3-k)h,\qquad
 b_i=\lfloor L_i/0.18\rfloor .
 \label{eq:slack}
\end{equation}
We hold a part permanently if $L_i<0$, even if a later job could restore its fixture. The calculation omits future waits and setups, so even a part with positive slack can miss its deadline.

\paragraph{Projecting the queues.}
For the production line we use rollout \citep{bertsekas} with sequence-dependent setups \citep{allahverdi}. For each candidate $i$ we copy the station calendars and serve $i$ first. Running jobs retain their finish times and are assumed to succeed. We then simulate released work in order of earliest possible start, breaking ties by station, deadline, ready time and ID. Each projected job must pass Eq.~\eqref{eq:slack}. Future arrivals and readings remain hidden.

We add $0.18p$ seconds to each projected operation, rounded to the nearest tick. Here $p$ is the drift probability for that product and station. This allowance approximates sensing time. A large reading can trigger calibration even without drift. The following priorities are specific to mixed production.
\begin{equation}
 i^*=\arg\min_i^{\rm lex}(-G_i,-P_i,C_i,F_i).
 \label{eq:roll}
\end{equation}
$G_i$ counts projected on-time parts and $P_i$ counts orders with both parts in that set. $C_i$ counts changeovers and $F_i$ sums the projected time from now to completion over those on-time parts. We break residual ties by due time, ready time and ID. Only the first choice commits the station. Scanning the remaining work at each step costs $O(qH^2)$ for $q$ candidates and $H$ operations.

On board 315 (Fig.~\ref{fig:arch}\textbf{c}), all three choices projected five on-time parts, two complete orders and five changeovers. The sum $F_i$ was 23.262\,s for X04 and 22.892\,s for either Y part. Y06 won by ID. The first projection did not anticipate the extra delivery.

\paragraph{When a second view is worth the delay.}
Planning under partial observation has guided sensing in insertion tasks \citep{pomdp,force}. Our first policy estimated pass probabilities from 256 paired trials per operation and route. A backward recursion valued spare calibrations downstream. Its reading bins had edges at 6, 10, 14 and 20\,mm, grouping observations on both sides of the 7\,mm trigger.

The guarded trigger calibrates if $b_i\geq1$ and $|y|>\tau$ for a reading $y$ in millimetres. At the final scan $\tau=7$. Upstream we use 8 if another eligible part is waiting at the same station or $b_i<2$, and 7 otherwise. Thus the queue alone can change the action only for $7<|y|\leq8$ and $b_i\geq2$ before inspection.
\subsection{Operation-specific report acceptance}\label{sec:runtime}
Suppose B presses X, loads Y and then presses X again. A delayed success report from the first X run can name the right station and skill. The adapter checks it against the pending request. For a report $r$, $\iota_r$ must match the request $\iota$ on epoch, resource, job, operation, procedure and skill version. Here the resource is a station, the job is a part and the procedure is its recipe.
\begin{equation}
 \begin{aligned}
 g(r)={}&\ind\{\iota_r=\iota\}\,\ind\{\mathrm{done,\ fresh,\ no\ veto}\}\\
        &{}\times\ind\{\mathrm{proof}=\mathrm{pass}\}.
 \end{aligned}
 \label{eq:gate}
\end{equation}
A report must arrive by the part deadline. Finishing a scan alone cannot release the part. The tool must cross all three targets.

The simulator creates the report at scheduled completion, echoes request identity and supplies a Boolean pass flag. This is neither independent attestation of the worker's version nor verification that the evidence is true. Identity checks cannot detect a false pass on the right job. A physical cell would still need independent safeguards \citep{iso} and a way to identify the part in the fixture after a restart.

\subsection{Offline qualification of a skill parameter}\label{sec:evolve}
A stroke that seats the X plunger often leaves Y short of the required travel. In the simulation the spring stiffness ranges from 1.1 to 2.2\,kN/m for X and from 3.1 to 5.1\,kN/m for Y, sampled uniformly. The updater can revise only the commanded stroke.

Learning a reset or recovery action \citep{eysenbach,recovery} addresses a failed attempt. Here we use contact tests to choose the stroke before production begins (Fig.~\ref{fig:arch}\textbf{a}). We compare 12, 14, 16 and 18\,mm on the same 96 centred Y contacts and choose the stroke with the most passes, favouring the shorter stroke in a tie. We freeze the candidate before comparing it with the 12\,mm parent on 128 fresh paired contacts. Let $D_i$ be the candidate's binary outcome minus the parent's on contact $i$. We adopt the candidate only if the one-sided 95\% \href{https://doi.org/10.1080/01621459.1963.10500830}{Hoeffding lower bound} is positive:
\[
 \bar D-\sqrt{2\log(20)/128}>0.
\]
Each production run starts with a fixed stroke configuration; the experiment does not switch versions while work is in flight. Travel limits, timing and acceptance tests remain fixed.
\section{Experiments and Results}
\subsection{Experimental Setup}\label{sec:example}
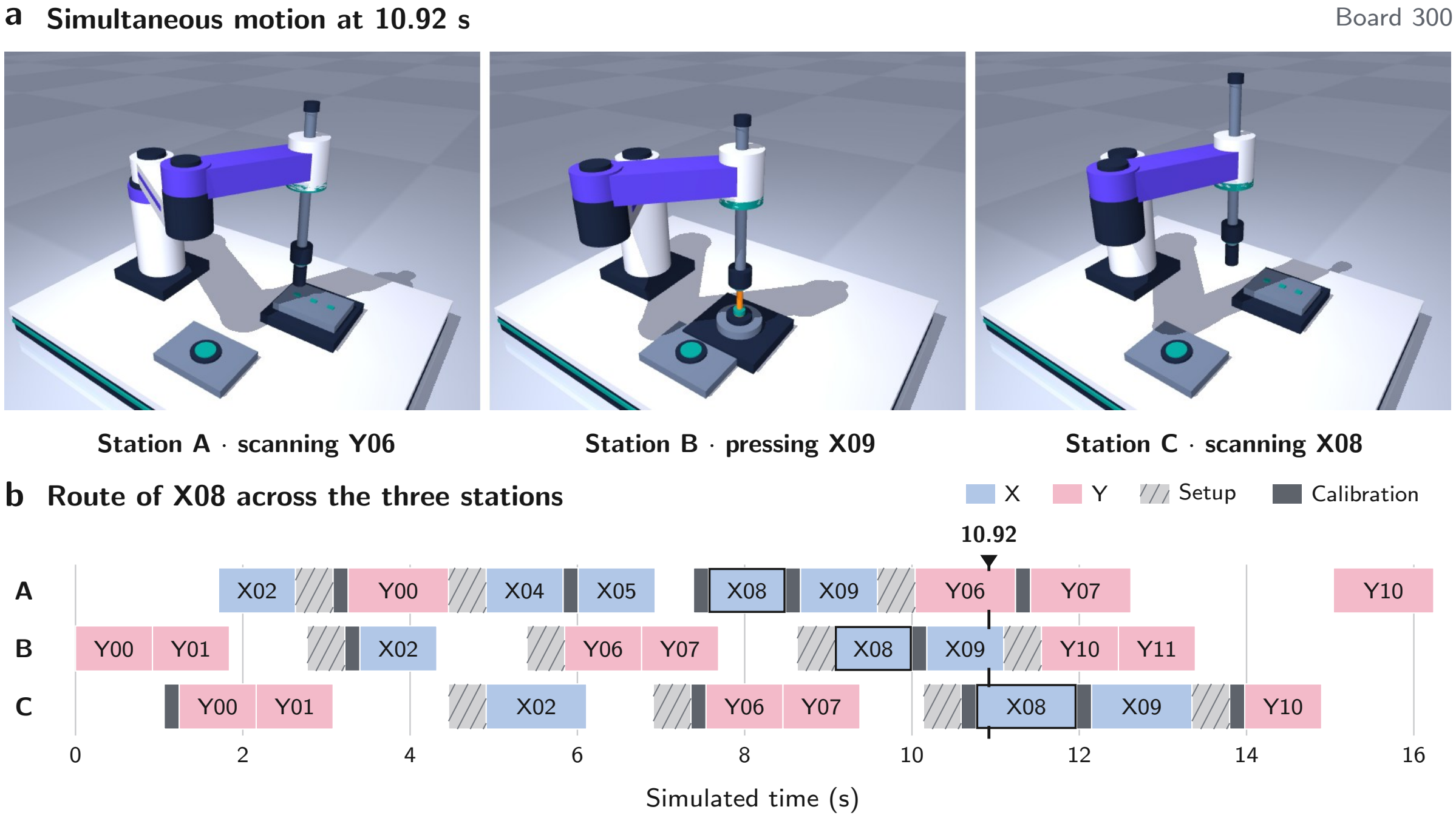
\begin{figure*}[t]
\centering
\begin{tikzpicture}[x=1pt,y=-1pt,line width=.6pt,draw=ink,text=ink,
every node/.style={inner sep=0pt,outer sep=0pt},>=Stealth]
\path[use as bounding box] (0,0) rectangle (450,257);
\node[anchor=west,text=ink,font=\sffamily\bfseries\fontsize{10.8}{11.8}\selectfont] at (0,7) {a};
\node[anchor=west,text=ink,font=\sffamily\bfseries\fontsize{8.6}{9.6}\selectfont] at (13,7.6) {Simultaneous motion at 10.92 s};
\node[anchor=east,text=grey,font=\sffamily\fontsize{7.6}{8.6}\selectfont] at (449,7) {Board 300};
\node[anchor=north west] at (0,18) {\includegraphics[width=448.3pt]{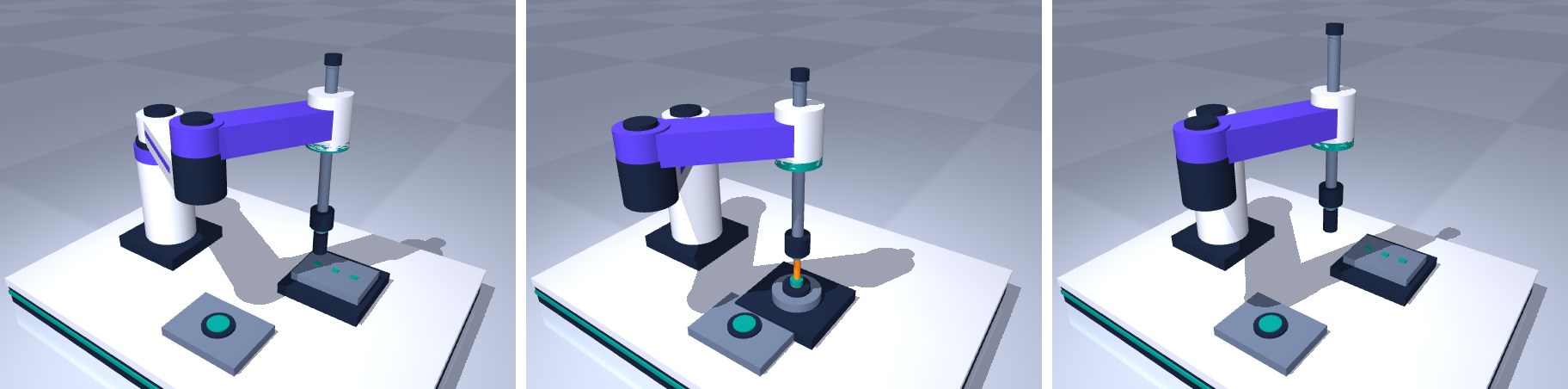}};
\node[anchor=center,text=ink,font=\sffamily\bfseries\fontsize{8}{9.0}\selectfont] at (75,140) {Station A $\cdot$ scanning Y06};
\node[anchor=center,text=ink,font=\sffamily\bfseries\fontsize{8}{9.0}\selectfont] at (225,140) {Station B $\cdot$ pressing X09};
\node[anchor=center,text=ink,font=\sffamily\bfseries\fontsize{8}{9.0}\selectfont] at (375,140) {Station C $\cdot$ scanning X08};
\node[anchor=west,text=ink,font=\sffamily\bfseries\fontsize{10.8}{11.8}\selectfont] at (0,155) {b};
\node[anchor=west,text=ink,font=\sffamily\bfseries\fontsize{8.6}{9.6}\selectfont] at (13,155.6) {Route of X08 across the three stations};
\path[fill=sky!80] (298,152) rectangle (307,158);
\node[anchor=west,text=ink,font=\sffamily\fontsize{7.2}{8.2}\selectfont] at (310,155) {X};
\path[fill=blush!63] (325,152) rectangle (334,158);
\node[anchor=west,text=ink,font=\sffamily\fontsize{7.2}{8.2}\selectfont] at (337,155) {Y};
\path[fill=silver!62] (352,152) rectangle (361,158);
\node[anchor=west,text=ink,font=\sffamily\fontsize{7.2}{8.2}\selectfont] at (364,155) {Setup};
\draw[grey!85,line width=.4pt] (354,152) -- (352,155.846);
\draw[grey!85,line width=.4pt] (358,152) -- (354.88,158);
\draw[grey!85,line width=.4pt] (361,153.923) -- (358.88,158);
\path[fill=grey] (393,152) rectangle (402,158);
\node[anchor=west,text=ink,font=\sffamily\fontsize{7.2}{8.2}\selectfont] at (405,155) {Calibration};
\draw[silver!72,line width=.45pt] (22,177) -- (22,230);
\node[anchor=center,text=ink,font=\sffamily\fontsize{7.3}{8.3}\selectfont] at (22,236) {0};
\draw[silver!72,line width=.45pt] (73.8537,177) -- (73.8537,230);
\node[anchor=center,text=ink,font=\sffamily\fontsize{7.3}{8.3}\selectfont] at (73.8537,236) {2};
\draw[silver!72,line width=.45pt] (125.707,177) -- (125.707,230);
\node[anchor=center,text=ink,font=\sffamily\fontsize{7.3}{8.3}\selectfont] at (125.707,236) {4};
\draw[silver!72,line width=.45pt] (177.561,177) -- (177.561,230);
\node[anchor=center,text=ink,font=\sffamily\fontsize{7.3}{8.3}\selectfont] at (177.561,236) {6};
\draw[silver!72,line width=.45pt] (229.415,177) -- (229.415,230);
\node[anchor=center,text=ink,font=\sffamily\fontsize{7.3}{8.3}\selectfont] at (229.415,236) {8};
\draw[silver!72,line width=.45pt] (281.268,177) -- (281.268,230);
\node[anchor=center,text=ink,font=\sffamily\fontsize{7.3}{8.3}\selectfont] at (281.268,236) {10};
\draw[silver!72,line width=.45pt] (333.122,177) -- (333.122,230);
\node[anchor=center,text=ink,font=\sffamily\fontsize{7.3}{8.3}\selectfont] at (333.122,236) {12};
\draw[silver!72,line width=.45pt] (384.976,177) -- (384.976,230);
\node[anchor=center,text=ink,font=\sffamily\fontsize{7.3}{8.3}\selectfont] at (384.976,236) {14};
\draw[silver!72,line width=.45pt] (436.829,177) -- (436.829,230);
\node[anchor=center,text=ink,font=\sffamily\fontsize{7.3}{8.3}\selectfont] at (436.829,236) {16};
\node[anchor=center,text=ink,font=\sffamily\bfseries\fontsize{8}{9.0}\selectfont] at (6,185) {A};
\path[fill=sky!80,draw=white,line width=.38pt] (66.3349,178) rectangle (90.1876,192);
\node[anchor=center,text=ink,font=\sffamily\fontsize{7.2}{8.2}\selectfont] at (78.2612,185) {X02};
\path[fill=silver!62,draw=white,line width=.38pt] (90.1876,178) rectangle (101.855,192);
\path[fill=grey,draw=white,line width=.38pt] (101.855,178) rectangle (106.521,192);
\path[fill=blush!63,draw=white,line width=.38pt] (106.521,178) rectangle (137.634,192);
\draw[grey!85,line width=.4pt] (92.1876,178) -- (90.1876,181.846);
\draw[grey!85,line width=.4pt] (96.1876,178) -- (90.1876,189.538);
\draw[grey!85,line width=.4pt] (100.188,178) -- (92.9076,192);
\draw[grey!85,line width=.4pt] (101.855,182.486) -- (96.9076,192);
\draw[grey!85,line width=.4pt] (101.855,190.179) -- (100.908,192);
\node[anchor=center,text=ink,font=\sffamily\fontsize{7.2}{8.2}\selectfont] at (122.078,185) {Y00};
\path[fill=silver!62,draw=white,line width=.38pt] (137.634,178) rectangle (149.301,192);
\path[fill=sky!80,draw=white,line width=.38pt] (149.301,178) rectangle (173.153,192);
\draw[grey!85,line width=.4pt] (139.634,178) -- (137.634,181.846);
\draw[grey!85,line width=.4pt] (143.634,178) -- (137.634,189.538);
\draw[grey!85,line width=.4pt] (147.634,178) -- (140.354,192);
\draw[grey!85,line width=.4pt] (149.301,182.486) -- (144.354,192);
\draw[grey!85,line width=.4pt] (149.301,190.179) -- (148.354,192);
\node[anchor=center,text=ink,font=\sffamily\fontsize{7.2}{8.2}\selectfont] at (161.227,185) {X04};
\path[fill=grey,draw=white,line width=.38pt] (173.153,178) rectangle (177.82,192);
\path[fill=sky!80,draw=white,line width=.38pt] (177.82,178) rectangle (201.673,192);
\node[anchor=center,text=ink,font=\sffamily\fontsize{7.2}{8.2}\selectfont] at (189.747,185) {X05};
\path[fill=grey,draw=white,line width=.38pt] (213.547,178) rectangle (218.214,192);
\path[fill=sky!80,draw=white,line width=.38pt] (218.214,178) rectangle (242.067,192);
\node[anchor=center,text=ink,font=\sffamily\fontsize{7.2}{8.2}\selectfont] at (230.141,185) {X08};
\path[fill=grey,draw=white,line width=.38pt] (242.067,178) rectangle (246.734,192);
\path[fill=sky!80,draw=white,line width=.38pt] (246.734,178) rectangle (270.587,192);
\node[anchor=center,text=ink,font=\sffamily\fontsize{7.2}{8.2}\selectfont] at (258.66,185) {X09};
\path[fill=silver!62,draw=white,line width=.38pt] (270.587,178) rectangle (282.254,192);
\path[fill=blush!63,draw=white,line width=.38pt] (282.254,178) rectangle (313.366,192);
\draw[grey!85,line width=.4pt] (272.587,178) -- (270.587,181.846);
\draw[grey!85,line width=.4pt] (276.587,178) -- (270.587,189.538);
\draw[grey!85,line width=.4pt] (280.587,178) -- (273.307,192);
\draw[grey!85,line width=.4pt] (282.254,182.486) -- (277.307,192);
\draw[grey!85,line width=.4pt] (282.254,190.179) -- (281.307,192);
\node[anchor=center,text=ink,font=\sffamily\fontsize{7.2}{8.2}\selectfont] at (297.81,185) {Y06};
\path[fill=grey,draw=white,line width=.38pt] (313.366,178) rectangle (318.033,192);
\path[fill=blush!63,draw=white,line width=.38pt] (318.033,178) rectangle (349.145,192);
\node[anchor=center,text=ink,font=\sffamily\fontsize{7.2}{8.2}\selectfont] at (333.589,185) {Y07};
\path[fill=blush!63,draw=white,line width=.38pt] (411.888,178) rectangle (443,192);
\node[anchor=center,text=ink,font=\sffamily\fontsize{7.2}{8.2}\selectfont] at (427.444,185) {Y10};
\path[draw=ink,line width=.65pt] (218.514,178.35) rectangle (241.767,191.65);
\node[anchor=center,text=ink,font=\sffamily\bfseries\fontsize{8}{9.0}\selectfont] at (6,203) {B};
\path[fill=blush!63,draw=white,line width=.38pt] (22,196) rectangle (45.8527,210);
\node[anchor=center,text=ink,font=\sffamily\fontsize{7.2}{8.2}\selectfont] at (33.9263,203) {Y00};
\path[fill=blush!63,draw=white,line width=.38pt] (45.8527,196) rectangle (69.7054,210);
\node[anchor=center,text=ink,font=\sffamily\fontsize{7.2}{8.2}\selectfont] at (57.779,203) {Y01};
\path[fill=silver!62,draw=white,line width=.38pt] (93.8173,196) rectangle (105.484,210);
\path[fill=grey,draw=white,line width=.38pt] (105.484,196) rectangle (110.151,210);
\path[fill=sky!80,draw=white,line width=.38pt] (110.151,196) rectangle (134.004,210);
\draw[grey!85,line width=.4pt] (95.8173,196) -- (93.8173,199.846);
\draw[grey!85,line width=.4pt] (99.8173,196) -- (93.8173,207.538);
\draw[grey!85,line width=.4pt] (103.817,196) -- (96.5373,210);
\draw[grey!85,line width=.4pt] (105.484,200.486) -- (100.537,210);
\draw[grey!85,line width=.4pt] (105.484,208.179) -- (104.537,210);
\node[anchor=center,text=ink,font=\sffamily\fontsize{7.2}{8.2}\selectfont] at (122.078,203) {X02};
\path[fill=silver!62,draw=white,line width=.38pt] (161.953,196) rectangle (173.62,210);
\path[fill=blush!63,draw=white,line width=.38pt] (173.62,196) rectangle (197.473,210);
\draw[grey!85,line width=.4pt] (163.953,196) -- (161.953,199.846);
\draw[grey!85,line width=.4pt] (167.953,196) -- (161.953,207.538);
\draw[grey!85,line width=.4pt] (171.953,196) -- (164.673,210);
\draw[grey!85,line width=.4pt] (173.62,200.486) -- (168.673,210);
\draw[grey!85,line width=.4pt] (173.62,208.179) -- (172.673,210);
\node[anchor=center,text=ink,font=\sffamily\fontsize{7.2}{8.2}\selectfont] at (185.546,203) {Y06};
\path[fill=blush!63,draw=white,line width=.38pt] (197.473,196) rectangle (221.326,210);
\node[anchor=center,text=ink,font=\sffamily\fontsize{7.2}{8.2}\selectfont] at (209.399,203) {Y07};
\path[fill=silver!62,draw=white,line width=.38pt] (245.697,196) rectangle (257.364,210);
\path[fill=sky!80,draw=white,line width=.38pt] (257.364,196) rectangle (281.217,210);
\draw[grey!85,line width=.4pt] (247.697,196) -- (245.697,199.846);
\draw[grey!85,line width=.4pt] (251.697,196) -- (245.697,207.538);
\draw[grey!85,line width=.4pt] (255.697,196) -- (248.417,210);
\draw[grey!85,line width=.4pt] (257.364,200.486) -- (252.417,210);
\draw[grey!85,line width=.4pt] (257.364,208.179) -- (256.417,210);
\node[anchor=center,text=ink,font=\sffamily\fontsize{7.2}{8.2}\selectfont] at (269.29,203) {X08};
\path[fill=grey,draw=white,line width=.38pt] (281.217,196) rectangle (285.883,210);
\path[fill=sky!80,draw=white,line width=.38pt] (285.883,196) rectangle (309.736,210);
\node[anchor=center,text=ink,font=\sffamily\fontsize{7.2}{8.2}\selectfont] at (297.81,203) {X09};
\path[fill=silver!62,draw=white,line width=.38pt] (309.736,196) rectangle (321.403,210);
\path[fill=blush!63,draw=white,line width=.38pt] (321.403,196) rectangle (345.256,210);
\draw[grey!85,line width=.4pt] (311.736,196) -- (309.736,199.846);
\draw[grey!85,line width=.4pt] (315.736,196) -- (309.736,207.538);
\draw[grey!85,line width=.4pt] (319.736,196) -- (312.456,210);
\draw[grey!85,line width=.4pt] (321.403,200.486) -- (316.456,210);
\draw[grey!85,line width=.4pt] (321.403,208.179) -- (320.456,210);
\node[anchor=center,text=ink,font=\sffamily\fontsize{7.2}{8.2}\selectfont] at (333.329,203) {Y10};
\path[fill=blush!63,draw=white,line width=.38pt] (345.256,196) rectangle (369.109,210);
\node[anchor=center,text=ink,font=\sffamily\fontsize{7.2}{8.2}\selectfont] at (357.182,203) {Y11};
\path[draw=ink,line width=.65pt] (257.664,196.35) rectangle (280.917,209.65);
\node[anchor=center,text=ink,font=\sffamily\bfseries\fontsize{8}{9.0}\selectfont] at (6,221) {C};
\path[fill=grey,draw=white,line width=.38pt] (49.4824,214) rectangle (54.1493,228);
\path[fill=blush!63,draw=white,line width=.38pt] (54.1493,214) rectangle (78.002,228);
\node[anchor=center,text=ink,font=\sffamily\fontsize{7.2}{8.2}\selectfont] at (66.0756,221) {Y00};
\path[fill=blush!63,draw=white,line width=.38pt] (78.002,214) rectangle (101.855,228);
\node[anchor=center,text=ink,font=\sffamily\fontsize{7.2}{8.2}\selectfont] at (89.9283,221) {Y01};
\path[fill=silver!62,draw=white,line width=.38pt] (137.634,214) rectangle (149.301,228);
\path[fill=sky!80,draw=white,line width=.38pt] (149.301,214) rectangle (180.413,228);
\draw[grey!85,line width=.4pt] (139.634,214) -- (137.634,217.846);
\draw[grey!85,line width=.4pt] (143.634,214) -- (137.634,225.538);
\draw[grey!85,line width=.4pt] (147.634,214) -- (140.354,228);
\draw[grey!85,line width=.4pt] (149.301,218.486) -- (144.354,228);
\draw[grey!85,line width=.4pt] (149.301,226.179) -- (148.354,228);
\node[anchor=center,text=ink,font=\sffamily\fontsize{7.2}{8.2}\selectfont] at (164.857,221) {X02};
\path[fill=silver!62,draw=white,line width=.38pt] (201.103,214) rectangle (212.77,228);
\path[fill=grey,draw=white,line width=.38pt] (212.77,214) rectangle (217.437,228);
\path[fill=blush!63,draw=white,line width=.38pt] (217.437,214) rectangle (241.289,228);
\draw[grey!85,line width=.4pt] (203.103,214) -- (201.103,217.846);
\draw[grey!85,line width=.4pt] (207.103,214) -- (201.103,225.538);
\draw[grey!85,line width=.4pt] (211.103,214) -- (203.823,228);
\draw[grey!85,line width=.4pt] (212.77,218.486) -- (207.823,228);
\draw[grey!85,line width=.4pt] (212.77,226.179) -- (211.823,228);
\node[anchor=center,text=ink,font=\sffamily\fontsize{7.2}{8.2}\selectfont] at (229.363,221) {Y06};
\path[fill=blush!63,draw=white,line width=.38pt] (241.289,214) rectangle (265.142,228);
\node[anchor=center,text=ink,font=\sffamily\fontsize{7.2}{8.2}\selectfont] at (253.216,221) {Y07};
\path[fill=silver!62,draw=white,line width=.38pt] (284.846,214) rectangle (296.513,228);
\path[fill=grey,draw=white,line width=.38pt] (296.513,214) rectangle (301.18,228);
\path[fill=sky!80,draw=white,line width=.38pt] (301.18,214) rectangle (332.292,228);
\draw[grey!85,line width=.4pt] (286.846,214) -- (284.846,217.846);
\draw[grey!85,line width=.4pt] (290.846,214) -- (284.846,225.538);
\draw[grey!85,line width=.4pt] (294.846,214) -- (287.566,228);
\draw[grey!85,line width=.4pt] (296.513,218.486) -- (291.566,228);
\draw[grey!85,line width=.4pt] (296.513,226.179) -- (295.566,228);
\node[anchor=center,text=ink,font=\sffamily\fontsize{7.2}{8.2}\selectfont] at (316.736,221) {X08};
\path[fill=grey,draw=white,line width=.38pt] (332.292,214) rectangle (336.959,228);
\path[fill=sky!80,draw=white,line width=.38pt] (336.959,214) rectangle (368.071,228);
\node[anchor=center,text=ink,font=\sffamily\fontsize{7.2}{8.2}\selectfont] at (352.515,221) {X09};
\path[fill=silver!62,draw=white,line width=.38pt] (368.071,214) rectangle (379.739,228);
\path[fill=grey,draw=white,line width=.38pt] (379.739,214) rectangle (384.405,228);
\path[fill=blush!63,draw=white,line width=.38pt] (384.405,214) rectangle (408.258,228);
\draw[grey!85,line width=.4pt] (370.071,214) -- (368.071,217.846);
\draw[grey!85,line width=.4pt] (374.071,214) -- (368.071,225.538);
\draw[grey!85,line width=.4pt] (378.071,214) -- (370.791,228);
\draw[grey!85,line width=.4pt] (379.739,218.486) -- (374.791,228);
\draw[grey!85,line width=.4pt] (379.739,226.179) -- (378.791,228);
\node[anchor=center,text=ink,font=\sffamily\fontsize{7.2}{8.2}\selectfont] at (396.332,221) {Y10};
\path[draw=ink,line width=.65pt] (301.48,214.35) rectangle (331.992,227.65);
\draw[ink,line width=.9pt] (305.121,175) -- (305.121,179);
\draw[ink,line width=.9pt] (305.121,191) -- (305.121,197);
\draw[ink,line width=.9pt] (305.121,209) -- (305.121,215);
\draw[ink,line width=.9pt] (305.121,227) -- (305.121,231);
\path[fill=ink] (302.421,174) -- (305.121,178) -- (307.821,174) -- cycle;
\node[anchor=center,text=ink,font=\sffamily\bfseries\fontsize{7.35}{8.35}\selectfont] at (305.121,167.5) {10.92};
\node[anchor=center,text=ink,font=\sffamily\fontsize{7.6}{8.6}\selectfont] at (232,250) {Simulated time (s)};
\end{tikzpicture}
\caption{\textbf{Concurrent work on two orders.}
\textbf{a}, Three views from the same simulation tick on board 300.
\textbf{b}, Outlines follow X08. The pointer locates the views above. Labels identify parts and white space indicates idle time. Across the original 144 verified boards, at least two arms moved for 52.81\% of elapsed time and all three moved for 11.40\%. Setup and calibration are excluded from motion.}
\label{fig:scara}
\end{figure*}

Follow part X08 through the three stations in Fig.~\ref{fig:scara}\textbf{b}. It leaves the press at B at 9.998\,s. At 10.92\,s, C is scanning X08, B is already pressing X09 from the same order and A is scanning Y06 from a different order (Fig.~\ref{fig:scara}\textbf{a}).

\noindent Each selective compliance assembly robot arm (SCARA) has two rotary joints, a vertical slide and position servos. \href{https://doi.org/10.1109/IROS.2012.6386109}{MuJoCo} 4.2.0 integrates each operation from a local home pose at 2\,ms intervals. The three models share an event clock. A station stays occupied from setup through motion. Although each motion is integrated in advance, its result remains hidden until completion. Transfers take 140\,ms and pass state between models. We omit unloading and conveyor dynamics.

Loading succeeds if the blank clears both jaws, the lateral error stays below 5\,mm for X or 4\,mm for Y, and the height error is below 4\,mm. Pressing requires contact, 7--12\,mm of plunger travel and less than 4.5\,mm of lateral error. For a scan to pass, a downward ray must cross three targets over a 130\,mm path.

\paragraph{Order arrivals and sensor drift.}
Each board lists six orders in random sequence, three per product. Each order releases two parts together. The first arrives at time zero. Subsequent gaps are 1.84, 2.50 or 3.16\,s according to the board's load stratum, with uniform jitter of $\pm0.16$\,s. Both parts are due 6.2, 7.6 or 8.9\,s after release, sampled uniformly per order. A change of family takes 450\,ms. Initial setup is free.

The sensor reads $y=\delta_k+b+\epsilon$ with Gaussian noise of standard deviation 1.25\,mm. Drift $b$, when present, has random sign and magnitude 16--24\,mm. Its probabilities at A, B and C are $(.12,.74,.48)$ for X and $(.70,.15,.46)$ for Y. A calibration takes 180\,ms and estimates depth bias from four synthetic fiducial pairs in two views. A raw or corrected offset beyond 10\,mm sends the tool to the nominal position. Each policy receives the same draws indexed by board, part and operation, even when dispatch order changes.
\paragraph{Order input.}
A local \href{https://huggingface.co/mlx-community/Qwen3-VL-2B-Instruct-4bit}{4-bit Qwen3-VL-2B-Instruct} model reads six orders from one image. The \href{https://github.com/DAGroup-PKU/PyRUA-Lean/tree/924b4157f7e78f4c54ef61d6fa8e018e58d0052d}{PyRUA-Lean agent loop} accepts one \texttt{robo.release} call with a six-code string, such as \texttt{X,Y,X,Y,Y,X}. Only orders that have arrived enter the queues. Local policies act on synthetic depth readings through the executor's \texttt{move\_to} command. The call returns the count of parts accepted on time.

We ran each system separately with the same prompt, a 28-token limit and temperature zero, rotating system order across boards. A malformed call held all twelve parts. For this evaluation, the simulator compared decoded rows with its generated manifest; a disagreement held both parts in the order. This check did not use an independent live manifest service. We allowed no retries and counted all issued parts.

\paragraph{Four implementations on the same line.}
All four image-based systems use the same PyRUA-Lean executor. We supplied the order tool, station simulator and dispatch rules. The first system uses one reading per operation. The second adds the two-view depth correction from \href{https://github.com/DataArcTech/Bayesian-RUA/tree/29b944ef0c5a32148b95c5d0cdea9e28f20e6133}{Bayesian-RUA} whenever time permits. The third calls that correction only above 7\,mm in magnitude. These three systems use earliest-due-date dispatch (EDD). CellRUA uses rollout and the guarded trigger. The comparison covers one component of Bayesian-RUA. Its failure tracker, exploration policy and grasp search are outside this task.

\paragraph{Verified-order comparisons.}
We supplied correct rows on the 60 image boards and 84 additional boards. The image and verified-order evaluations therefore overlap. On the 144 verified-order boards, we cross EDD and rollout with the fixed 7\,mm and guarded triggers. Additional dispatch rules include least slack, which ranks by due time minus nominal remaining route time, and family-first, which prioritizes the current fixture family and then uses EDD. Both use the setup-aware feasibility check; the least-slack priority itself omits setup. On 144 new boards from the same generator, we vary sensing-time allowances in the rollout without changing the actual calibration time.

\paragraph{Metrics and timing.}
The primary metric is the fraction of all issued parts accepted by their deadlines after passing all operations; a complete order requires two on-time passes. Because parts on one board share stations, we resample whole boards within arrival-gap strata, keeping compared policies paired, and use 20,000 bootstrap samples for pointwise 95\% percentile intervals. The simulated production clock includes waiting, setup, sensing, motion and transfers. It starts after image inference and excludes external communication; internal report acceptance is evaluated at scheduled completion. We report host inference and local dispatch timing separately.

\paragraph{Report acceptance protocol.}
For 108 requests (three route contexts, three steps and twelve parts), we submit a valid report and ten single faults to the predicate, with and without identity matching. Recipe is part of the specified identity but is not independently varied. We also test repeated visits using two fictitious pumps and visit windows of 90--105 and 95--110\,s. For each second visit, we submit four reports sampled at 100\,s, one per pump and visit, and a matching report sampled at 94\,s. Neither check sends asynchronous messages to a deployed controller.

\newcommand{\imageresults}{%
\subsection{Order-Image Evaluation and Timing}\label{sec:eval}

\begin{table*}[t]
\caption{\textbf{Performance starting from order images.} Each system received 60 boards with 360 orders and 720 parts. The difference is CellRUA's acceptance fraction minus that of the listed system, in percentage points.}
\label{tab:live}
\small\renewcommand{\arraystretch}{1.15}
\begin{tabular*}{\linewidth}{@{\extracolsep{\fill}}lrrrr@{}}
\toprule
Dispatch and sensing & Passed & On time & Orders & Difference [95\% CI]\\
\midrule
EDD, single reading & 261 & 36.25\% & 61 & $18.75\ [15.28,22.22]$\\
EDD, calibrate if feasible & 356 & 49.44\% & 134 & $5.56\ [3.47,7.78]$\\
EDD, 7\,mm & 379 & 52.64\% & 151 & $2.36\ [0.56,4.17]$\\
CellRUA, guarded & 396 & 55.00\% & 160 & ---\\
\bottomrule
\end{tabular*}
\end{table*}
\noindent CellRUA delivered 17 more parts than EDD at 7\,mm (Table~\ref{tab:live}). Nine more orders arrived complete. The order-level difference of 2.50 percentage points had a 95\% interval of $[-0.83,6.11]$.

\paragraph{Order-reading errors.}
For each board the four calls produced the same answer. Of 60 boards, 38 were correct, eleven malformed calls held 132 parts and wrong rows on eleven boards held 42 more. Each system lost 174 parts before motion. CellRUA then lost 135 to insufficient time and 15 to failed simulated operation tests.

Supplying correct rows for the same boards raised CellRUA's count to 523 and the fixed trigger's to 505. Restoring 174 parts to the queues recovered only 127 deliveries for CellRUA. Those parts had to share the robots with the orders already admitted.

\paragraph{Controller and model timing.}
After warm-up, median image inference took 1.21\,s and the median wall time of the agent call was 1.46\,s on the host. On an Apple M5, 4,255 CellRUA dispatch decisions on the original 144 verified boards took 0.056\,ms at the median and 1.55\,ms at the 99th percentile. The local timer starts after initial eligibility and negative-slack filtering and includes queue construction, selection and the calibration decision. It excludes inference, depth correction and dynamics. Neither timing provides an end-to-end deadline measurement for a physical cell or a worst-case bound.}
\subsection{Main Comparison: Dispatch and Sensing}\label{sec:results}
We first test whether dispatch improves on-time delivery when the order input and calibration trigger are held fixed. Table~\ref{tab:queue} compares scheduling and sensing on the 144 boards with verified orders.

\begin{table*}[t]
\caption{\textbf{On-time output with verified orders.} Each row covers 1,728 parts in 864 orders. Rate is the number of accepted parts per 100 simulated seconds. Changes count fixture switches and requests count two-view calibrations.}
\label{tab:queue}
\small\renewcommand{\arraystretch}{1.13}
\begin{tabular*}{\linewidth}{@{\extracolsep{\fill}}llrrrrr@{}}
\toprule
Dispatch & Sensing & Parts & Orders & Rate & Changes & Requests\\
\midrule
EDD & Single reading & 821 & 195 & 31.44 & 1,145 & 0\\
EDD & Whenever feasible & 1,114 & 433 & 41.19 & 1,092 & 3,877\\
EDD & Earlier policy & 1,206 & 494 & 44.76 & 1,130 & 1,976\\
EDD & 8\,mm & 1,220 & 504 & 45.31 & 1,136 & 1,783\\
Least slack & 7\,mm & 1,207 & 482 & 44.65 & 1,207 & 1,938\\
Same family first & 7\,mm & 1,209 & 521 & 45.01 & 968 & 1,936\\
\midrule
EDD & 7\,mm & 1,215 & 500 & 45.22 & 1,119 & 1,904\\
EDD & Guarded & 1,218 & 500 & 45.20 & 1,135 & 1,868\\
Rollout & 7\,mm & 1,250 & 519 & 46.27 & 1,176 & 1,964\\
\textbf{Rollout (CellRUA)} & Guarded & \textbf{1,250} & 519 & 46.32 & 1,181 & 1,925\\
\bottomrule
\end{tabular*}
\end{table*}
\noindent Holding the 7\,mm trigger fixed, rollout gained 35 parts. Holding EDD fixed, the guarded trigger gained three. Under rollout the guard saved 39 requests, with a change of 0.00 percentage points $[-0.29,0.35]$. Seven parts gained acceptance and seven lost it. Compared with EDD at 7\,mm, CellRUA made 21 more requests.

The combined CellRUA policy accepted 72.34\% of parts against 70.31\% for EDD at 7\,mm. Of the 35 extra deliveries, 29 came from fewer holds for lack of time (474 to 445) and six from fewer simulated operation failures (39 to 33). The mean wait per executed operation fell from 719 to 675\,ms despite 62 more changeovers.

\begin{figure*}[t]
\centering
\begin{tikzpicture}[x=1pt,y=-1pt,line width=.6pt,draw=ink,text=ink,
every node/.style={inner sep=0pt,outer sep=0pt},>=Stealth]
\path[use as bounding box] (0,0) rectangle (450,118);
\node[anchor=west,text=ink,font=\sffamily\bfseries\fontsize{10.8}{11.8}\selectfont] at (0,7) {a};
\node[anchor=west,text=ink,font=\sffamily\bfseries\fontsize{8.6}{9.6}\selectfont] at (13,7.6) {On-time acceptance by arrival gap};
\node[anchor=west,text=ink,font=\sffamily\bfseries\fontsize{10.8}{11.8}\selectfont] at (298,7) {b};
\node[anchor=west,text=ink,font=\sffamily\bfseries\fontsize{8.6}{9.6}\selectfont] at (311,7.6) {Deliveries by product};
\node[anchor=west,text=grey,font=\sffamily\fontsize{7.5}{8.5}\selectfont] at (1,23) {Gap (s)};
\node[anchor=west,text=grey,font=\sffamily\fontsize{7.5}{8.5}\selectfont] at (197,23) {Difference [95\% CI]};
\draw[silver!65,line width=.4pt] (60.5,27) -- (60.5,90);
\node[anchor=center,text=ink,font=\sffamily\fontsize{7.2}{8.2}\selectfont] at (60.5,97) {$-1$};
\draw[grey,line width=.8pt] (80,27) -- (80,90);
\node[anchor=center,text=ink,font=\sffamily\fontsize{7.2}{8.2}\selectfont] at (80,97) {0};
\draw[silver!65,line width=.4pt] (99.5,27) -- (99.5,90);
\node[anchor=center,text=ink,font=\sffamily\fontsize{7.2}{8.2}\selectfont] at (99.5,97) {1};
\draw[silver!65,line width=.4pt] (119,27) -- (119,90);
\node[anchor=center,text=ink,font=\sffamily\fontsize{7.2}{8.2}\selectfont] at (119,97) {2};
\draw[silver!65,line width=.4pt] (138.5,27) -- (138.5,90);
\node[anchor=center,text=ink,font=\sffamily\fontsize{7.2}{8.2}\selectfont] at (138.5,97) {3};
\draw[silver!65,line width=.4pt] (158,27) -- (158,90);
\node[anchor=center,text=ink,font=\sffamily\fontsize{7.2}{8.2}\selectfont] at (158,97) {4};
\draw[silver!65,line width=.4pt] (177.5,27) -- (177.5,90);
\node[anchor=center,text=ink,font=\sffamily\fontsize{7.2}{8.2}\selectfont] at (177.5,97) {5};
\node[anchor=west,text=ink,font=\sffamily\fontsize{7.65}{8.65}\selectfont] at (1,34) {1.84};
\draw[blue,line width=1.1pt] (100.313,34) -- (178.177,34);
\draw[blue,line width=.8pt] (100.313,31.6) -- (100.313,36.4);
\draw[blue,line width=.8pt] (178.177,31.6) -- (178.177,36.4);
\path[fill=blue] (137.552,34) circle (2.6pt);
\node[anchor=west,text=ink,font=\sffamily\fontsize{7.6}{8.6}\selectfont] at (197,34) {+2.95  [1.04, 5.03]};
\node[anchor=west,text=ink,font=\sffamily\fontsize{7.65}{8.65}\selectfont] at (1,50) {2.50};
\draw[blue,line width=1.1pt] (83.3852,50) -- (154.478,50);
\draw[blue,line width=.8pt] (83.3852,47.6) -- (83.3852,52.4);
\draw[blue,line width=.8pt] (154.478,47.6) -- (154.478,52.4);
\path[fill=blue] (117.239,50) circle (2.6pt);
\node[anchor=west,text=ink,font=\sffamily\fontsize{7.6}{8.6}\selectfont] at (197,50) {+1.91  [0.17, 3.82]};
\node[anchor=west,text=ink,font=\sffamily\fontsize{7.65}{8.65}\selectfont] at (1,66) {3.16};
\draw[blue,line width=1.1pt] (66.4592,66) -- (140.938,66);
\draw[blue,line width=.8pt] (66.4592,63.6) -- (66.4592,68.4);
\draw[blue,line width=.8pt] (140.938,63.6) -- (140.938,68.4);
\path[fill=blue] (103.698,66) circle (2.6pt);
\node[anchor=west,text=ink,font=\sffamily\fontsize{7.6}{8.6}\selectfont] at (197,66) {+1.22  [$-$0.69, 3.13]};
\node[anchor=west,text=ink,font=\sffamily\bfseries\fontsize{7.65}{8.65}\selectfont] at (1,82) {Overall};
\draw[ink,line width=1.1pt] (99.1841,82) -- (140.938,82);
\draw[ink,line width=.8pt] (99.1841,79.6) -- (99.1841,84.4);
\draw[ink,line width=.8pt] (140.938,79.6) -- (140.938,84.4);
\path[fill=ink] (117.197,79.7) rectangle (121.797,84.3);
\node[anchor=west,text=ink,font=\sffamily\bfseries\fontsize{7.6}{8.6}\selectfont] at (197,82) {+2.03  [0.98, 3.13]};
\node[anchor=center,text=ink,font=\sffamily\fontsize{7.6}{8.6}\selectfont] at (119,110) {Change in on-time share (percentage points)};
\node[anchor=west,text=grey,font=\sffamily\fontsize{7.5}{8.5}\selectfont] at (301,23) {864 parts per product};
\draw[silver!65,line width=.4pt] (325.4,87) -- (325.4,90);
\node[anchor=center,text=ink,font=\sffamily\fontsize{7.2}{8.2}\selectfont] at (325.4,97) {$-40$};
\draw[grey,line width=.8pt] (365,27) -- (365,90);
\node[anchor=center,text=ink,font=\sffamily\fontsize{7.2}{8.2}\selectfont] at (365,97) {0};
\draw[silver!65,line width=.4pt] (404.6,87) -- (404.6,90);
\node[anchor=center,text=ink,font=\sffamily\fontsize{7.2}{8.2}\selectfont] at (404.6,97) {40};
\draw[silver!65,line width=.4pt] (444.2,87) -- (444.2,90);
\node[anchor=center,text=ink,font=\sffamily\fontsize{7.2}{8.2}\selectfont] at (444.2,97) {80};
\node[anchor=west,text=ink,font=\sffamily\bfseries\fontsize{8.4}{9.4}\selectfont] at (303,42) {X};
\path[fill=blue] (365,36) rectangle (425.39,48);
\node[anchor=west,text=ink,font=\sffamily\bfseries\fontsize{7.8}{8.8}\selectfont] at (429.39,42) {+61};
\node[anchor=west,text=ink,font=\sffamily\bfseries\fontsize{8.4}{9.4}\selectfont] at (303,74) {Y};
\path[fill=rose] (339.26,68) rectangle (365,80);
\node[anchor=east,text=ink,font=\sffamily\bfseries\fontsize{7.8}{8.8}\selectfont] at (335.26,74) {$-$26};
\node[anchor=center,text=ink,font=\sffamily\fontsize{7.6}{8.6}\selectfont] at (383,110) {Change in accepted parts};
\end{tikzpicture}
\caption{\textbf{Who benefits from the change in schedule and trigger?}
\textbf{a}, CellRUA minus EDD at 7\,mm, with pointwise 95\% paired bootstrap intervals. Each nominal arrival gap covers 48 boards. The square represents all 144.
\textbf{b}, Differences in accepted parts out of 864 issued for each product.}
\label{fig:load}
\end{figure*}
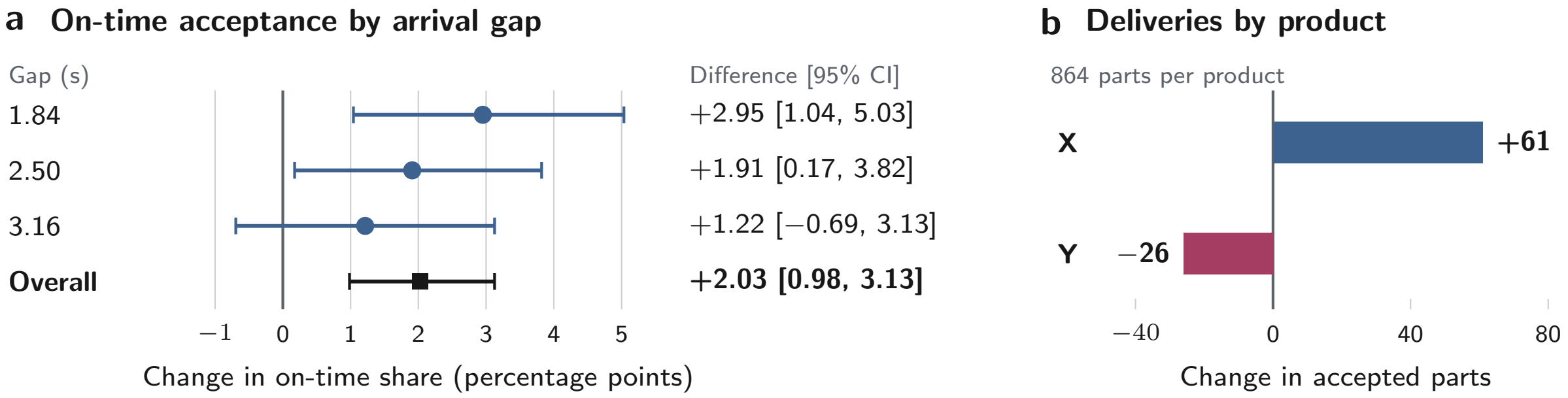
\noindent Compared with EDD at 7\,mm, the combined policy gained on 46 boards, lost on 20 and tied on 78. The overall gain was 2.03 percentage points $[0.98,3.13]$; this interval does not quantify the dispatch-only contrast. The largest estimate occurred at the shortest arrival gap (Fig.~\ref{fig:load}\textbf{a}). The interval at the longest gap includes zero. We did not test a trend. X rose from 557 to 618 accepted parts while Y fell from 658 to 632 (Fig.~\ref{fig:load}\textbf{b}). Giving priority to the current family completed 521 orders against 519 for CellRUA, a difference for CellRUA of $-0.23$ points $[-2.08,1.50]$.

\paragraph{Illustrative schedule.}
On board 315, changing only dispatch from EDD to rollout led station B to load Y06 and Y07 before pressing X04 (Fig.~\ref{fig:arch}\textbf{c}). With EDD, Y07 reached inspection with 0.404\,s left for a 1.20\,s scan. With rollout, Y07 cleared inspection at 12.54\,s and the last X part finished 0.36\,s early. Both schedules used 13 calibrations. This selected pair illustrates queue propagation rather than estimating an average effect.

\paragraph{Serial sensing checks.}
In a serial replay the earlier policy and the 7\,mm trigger disagreed on 230 of 1,440 parts. Outcomes matched for 188. Skipping calibration at loading saved 16 parts. In 25 of the 26 losses, the operation failed at the first skipped calibration. Nine losses began at the final scan, where there was no later use for the saved time.

In a separate replication without queues, the earlier policy, 7\,mm, 8\,mm and guarded rules accepted 1,346, 1,340, 1,346 and 1,347 parts in 160 nine-part blocks. The earlier policy's ten-part deficit against 7\,mm reversed sign. The guard gained just 0.07 points $[-0.63,0.76]$ over the earlier policy.
\subsection{Ablations: Sensing Reserve and Guard}\label{sec:controls}
Could a single allowance for calibration serve every station? We ran 144 new boards with verified orders (IDs 600--743, 48 per arrival gap). We used new draws from the same generator and kept the skill versions and controller settings fixed.

\begin{figure*}[t]
\centering
\begin{tikzpicture}[x=1pt,y=-1pt,line width=.6pt,draw=ink,text=ink,
every node/.style={inner sep=0pt,outer sep=0pt},>=Stealth]
\path[use as bounding box] (0,0) rectangle (450,154);
\node[anchor=west,text=ink,font=\sffamily\bfseries\fontsize{10.8}{11.8}\selectfont] at (0,7) {a};
\node[anchor=west,text=ink,font=\sffamily\bfseries\fontsize{8.6}{9.6}\selectfont] at (13,7.6) {CellRUA minus each alternative};
\node[anchor=west,text=ink,font=\sffamily\bfseries\fontsize{10.8}{11.8}\selectfont] at (317,7) {b};
\node[anchor=west,text=ink,font=\sffamily\bfseries\fontsize{8.6}{9.6}\selectfont] at (330,7.6) {Boards by outcome};
\node[anchor=west,text=grey,font=\sffamily\fontsize{7.5}{8.5}\selectfont] at (1,23) {Alternative};
\node[anchor=west,text=grey,font=\sffamily\fontsize{7.5}{8.5}\selectfont] at (221,23) {Difference [95\% CI]};
\draw[silver!62,line width=.4pt] (117.6,30) -- (117.6,122);
\node[anchor=center,text=ink,font=\sffamily\fontsize{7.3}{8.3}\selectfont] at (117.6,131) {$-1$};
\draw[grey,line width=.85pt] (135,30) -- (135,122);
\node[anchor=center,text=ink,font=\sffamily\fontsize{7.3}{8.3}\selectfont] at (135,131) {0};
\draw[silver!62,line width=.4pt] (152.4,30) -- (152.4,122);
\node[anchor=center,text=ink,font=\sffamily\fontsize{7.3}{8.3}\selectfont] at (152.4,131) {1};
\draw[silver!62,line width=.4pt] (169.8,30) -- (169.8,122);
\node[anchor=center,text=ink,font=\sffamily\fontsize{7.3}{8.3}\selectfont] at (169.8,131) {2};
\draw[silver!62,line width=.4pt] (187.2,30) -- (187.2,122);
\node[anchor=center,text=ink,font=\sffamily\fontsize{7.3}{8.3}\selectfont] at (187.2,131) {3};
\draw[silver!62,line width=.4pt] (204.6,30) -- (204.6,122);
\node[anchor=center,text=ink,font=\sffamily\fontsize{7.3}{8.3}\selectfont] at (204.6,131) {4};
\node[anchor=center,text=blue,font=\sffamily\bfseries\fontsize{7.5}{8.5}\selectfont] at (332,23) {Gain};
\node[anchor=center,text=grey,font=\sffamily\bfseries\fontsize{7.5}{8.5}\selectfont] at (380,23) {Tie};
\node[anchor=center,text=rose,font=\sffamily\bfseries\fontsize{7.5}{8.5}\selectfont] at (428,23) {Loss};
\node[anchor=west,text=ink,font=\sffamily\fontsize{7.6}{8.6}\selectfont] at (1,38) {EDD, 7\,mm};
\draw[blue,line width=1.05pt] (169.236,38) -- (206.493,38);
\draw[blue,line width=.85pt] (169.236,35.75) -- (169.236,40.25);
\draw[blue,line width=.85pt] (206.493,35.75) -- (206.493,40.25);
\path[fill=blue] (187.361,38) circle (2.35pt);
\node[anchor=west,text=ink,font=\sffamily\fontsize{7.6}{8.6}\selectfont] at (221,38) {+3.01  [1.97, 4.11]};
\node[anchor=center,text=blue,font=\sffamily\fontsize{8}{9.0}\selectfont] at (332,38) {48};
\node[anchor=center,text=ink,font=\sffamily\fontsize{8}{9.0}\selectfont] at (380,38) {86};
\node[anchor=center,text=rose,font=\sffamily\fontsize{8}{9.0}\selectfont] at (428,38) {10};
\node[anchor=west,text=ink,font=\sffamily\fontsize{7.6}{8.6}\selectfont] at (1,57) {EDD, guarded};
\draw[blue,line width=1.05pt] (163.194,57) -- (201.458,57);
\draw[blue,line width=.85pt] (163.194,54.75) -- (163.194,59.25);
\draw[blue,line width=.85pt] (201.458,54.75) -- (201.458,59.25);
\path[fill=blue] (182.326,57) circle (2.35pt);
\node[anchor=west,text=ink,font=\sffamily\fontsize{7.6}{8.6}\selectfont] at (221,57) {+2.72  [1.62, 3.82]};
\node[anchor=center,text=blue,font=\sffamily\fontsize{8}{9.0}\selectfont] at (332,57) {46};
\node[anchor=center,text=ink,font=\sffamily\fontsize{8}{9.0}\selectfont] at (380,57) {87};
\node[anchor=center,text=rose,font=\sffamily\fontsize{8}{9.0}\selectfont] at (428,57) {11};
\node[anchor=west,text=ink,font=\sffamily\fontsize{7.6}{8.6}\selectfont] at (1,76) {No allowance};
\draw[blue,line width=1.05pt] (130.972,76) -- (164.201,76);
\draw[blue,line width=.85pt] (130.972,73.75) -- (130.972,78.25);
\draw[blue,line width=.85pt] (164.201,73.75) -- (164.201,78.25);
\path[fill=blue] (147.083,76) circle (2.35pt);
\node[anchor=west,text=ink,font=\sffamily\fontsize{7.6}{8.6}\selectfont] at (221,76) {+0.69  [$-$0.23, 1.68]};
\node[anchor=center,text=blue,font=\sffamily\fontsize{8}{9.0}\selectfont] at (332,76) {24};
\node[anchor=center,text=ink,font=\sffamily\fontsize{8}{9.0}\selectfont] at (380,76) {104};
\node[anchor=center,text=rose,font=\sffamily\fontsize{8}{9.0}\selectfont] at (428,76) {16};
\node[anchor=west,text=ink,font=\sffamily\bfseries\fontsize{7.6}{8.6}\selectfont] at (1,95) {Uniform allowance};
\draw[ink,line width=1.05pt] (126.944,95) -- (139.028,95);
\draw[ink,line width=.85pt] (126.944,92.75) -- (126.944,97.25);
\draw[ink,line width=.85pt] (139.028,92.75) -- (139.028,97.25);
\path[fill=ink] (130.686,92.7) rectangle (135.286,97.3);
\node[anchor=west,text=ink,font=\sffamily\bfseries\fontsize{7.6}{8.6}\selectfont] at (221,95) {$-$0.12  [$-$0.46, 0.23]};
\node[anchor=center,text=blue,font=\sffamily\bfseries\fontsize{8}{9.0}\selectfont] at (332,95) {4};
\node[anchor=center,text=ink,font=\sffamily\bfseries\fontsize{8}{9.0}\selectfont] at (380,95) {134};
\node[anchor=center,text=rose,font=\sffamily\bfseries\fontsize{8}{9.0}\selectfont] at (428,95) {6};
\node[anchor=west,text=ink,font=\sffamily\fontsize{7.6}{8.6}\selectfont] at (1,114) {Fixed 7\,mm trigger};
\draw[blue,line width=1.05pt] (129.965,114) -- (143.056,114);
\draw[blue,line width=.85pt] (129.965,111.75) -- (129.965,116.25);
\draw[blue,line width=.85pt] (143.056,111.75) -- (143.056,116.25);
\path[fill=blue] (136.007,114) circle (2.35pt);
\node[anchor=west,text=ink,font=\sffamily\fontsize{7.6}{8.6}\selectfont] at (221,114) {+0.06  [$-$0.29, 0.46]};
\node[anchor=center,text=blue,font=\sffamily\fontsize{8}{9.0}\selectfont] at (332,114) {4};
\node[anchor=center,text=ink,font=\sffamily\fontsize{8}{9.0}\selectfont] at (380,114) {136};
\node[anchor=center,text=rose,font=\sffamily\fontsize{8}{9.0}\selectfont] at (428,114) {4};
\draw[silver!85,line width=.45pt] (0,66.5) -- (450,66.5);
\draw[silver!85,line width=.45pt] (0,104.5) -- (450,104.5);
\node[anchor=center,text=ink,font=\sffamily\fontsize{7.5}{8.5}\selectfont] at (164,145) {Percentage points};
\node[anchor=center,text=ink,font=\sffamily\fontsize{7.5}{8.5}\selectfont] at (380,145) {144 paired boards};
\end{tikzpicture}
\caption{\textbf{Delivery under alternative dispatch and sensing rules.}
\textbf{a}, CellRUA minus the indicated policy. The zero and uniform (square) allowances retain the guarded trigger. The last row fixes the trigger under the detailed forecast. Bars show paired 95\% intervals.
\textbf{b}, Counts of boards on which CellRUA delivered more, the same or fewer parts.}
\label{fig:controls}
\end{figure*}
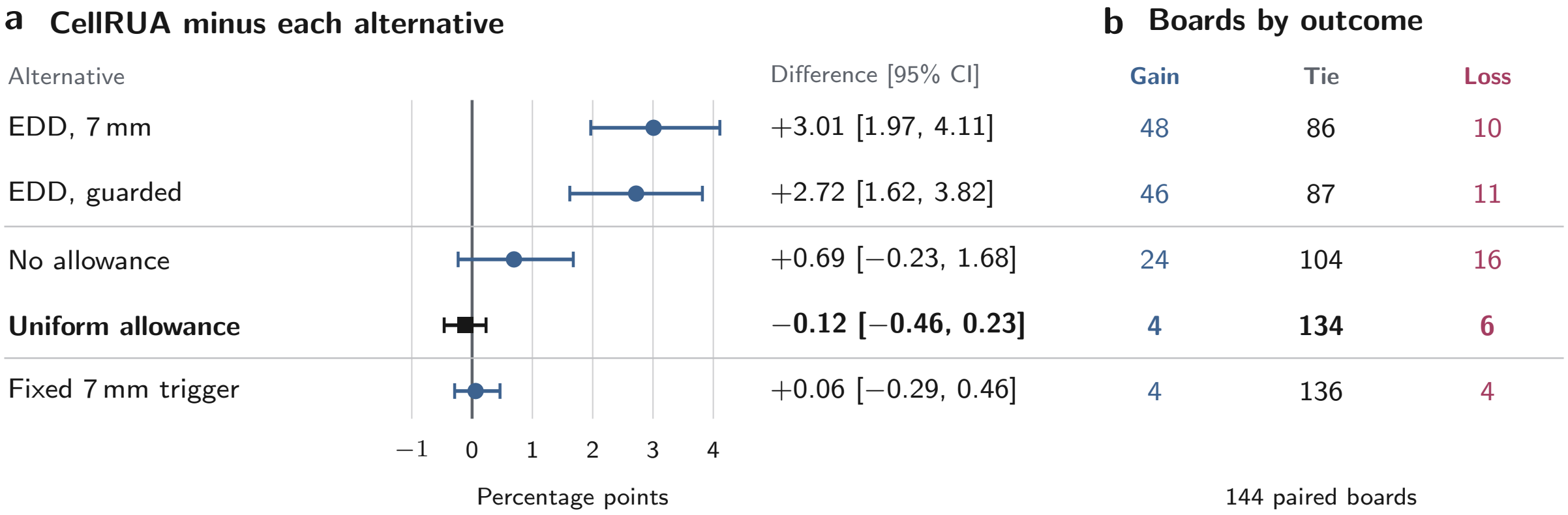

For each trigger we compared EDD with three versions of rollout (Table~\ref{tab:controls}). The projections reserved zero time, a uniform allowance or the product- and station-specific allowance in Section~\ref{sec:rule}. The mean of the six drift probabilities was $2.65/6$. Multiplying by 180\,ms gave 79.5\,ms, rounded to 80\,ms. Every calibration executed in simulation took 180\,ms.
\begin{table*}[t]
\caption{\textbf{Time reserved in the projection and time spent on the line.} All rows use the same 144 new boards. Each reports accepted parts, complete orders and actual requests. EDD makes no projection.}
\label{tab:controls}
\small\renewcommand{\arraystretch}{1.10}
\begin{tabular*}{\linewidth}{@{\extracolsep{\fill}}llrrrrrr@{}}
\toprule
& & \multicolumn{3}{c}{7\,mm trigger} & \multicolumn{3}{c}{Guarded trigger}\\
\cmidrule(lr){3-5}\cmidrule(l){6-8}
Dispatch & Allowance & Parts & Orders & Requests & Parts & Orders & Requests\\
\midrule
EDD & --- & 1,236 & 502 & 1,947 & 1,241 & 505 & 1,911\\
Rollout & None & 1,275 & 519 & 2,003 & 1,276 & 521 & 1,963\\
Rollout & Uniform 80\,ms & 1,291 & 533 & 2,006 & 1,290 & 537 & 1,963\\
Rollout & By product and station & 1,287 & 533 & 1,998 & 1,288 & 537 & 1,959\\
\bottomrule
\end{tabular*}
\end{table*}
\noindent CellRUA delivered 52 more parts than EDD at 7\,mm. Even rollout with no allowance gained 39 parts over EDD when both used 7\,mm. Against the uniform allowance with the guarded trigger, CellRUA delivered two fewer parts and the same number of complete orders. The paired difference was $-0.12$ percentage points $[-0.46,0.23]$ (Fig.~\ref{fig:controls}\textbf{a}). The two schedules delivered the same count on 134 boards (Fig.~\ref{fig:controls}\textbf{b}). The data do not establish an advantage for the more detailed forecast.

\paragraph{When a waiting part changes a calibration decision.}
On board 600, B read 7.35\,mm for Y10 with 3.096\,s of slack. Ignoring the queue, the controller calibrated. With Y11 waiting, the guarded trigger skipped that view. Y11 started at 11.26 instead of 11.44\,s. Both schedules delivered eight parts (Fig.~\ref{fig:arch}\textbf{d}).

In an exploratory replay we removed each input to the guard in turn, retaining the requirement that a view must fit. With slack alone the line delivered 1,287 parts using 1,997 requests. With queue pressure alone it delivered 1,288 using 1,960. Across 4,362 CellRUA operations, the waiting part alone changed the decision in 41 observed states. The net saving relative to slack alone was 38 requests because subsequent queues also changed.

\imageresults

\subsection{Operation Report Matching}
Both predicates accepted all valid reports and rejected the status or proof faults (Table~\ref{tab:logic}). The full predicate also rejected all 540 identity faults; the predicate without identity matching accepted them. In the repeated-visit check, using the pump ID alone admitted both correct readings and both earlier visits to the same pump. With a visit number in the job ID, only the two correct readings passed.

\begin{table*}[t]
\caption{\textbf{Reports that would let a part advance.} The two implementations received the same 1,188 reports. Entries in the last two columns count permissions to proceed.}
\label{tab:logic}
\small\renewcommand{\arraystretch}{1.14}
\begin{tabular*}{\linewidth}{@{\extracolsep{\fill}}lrrr@{}}
\toprule
Input & Reports & Full check & No identity check\\
\midrule
Valid report & 108 & 108 & 108\\
Wrong epoch, station, part, operation or version & 540 & 0 & 540\\
Missing or failed proof, veto, expiry or pending status & 540 & 0 & 0\\
\bottomrule
\end{tabular*}
\end{table*}

\subsection{Offline Stroke Qualification}
On the 96 development contacts, commands of 12, 14, 16 and 18\,mm produced 23, 87, 96 and 96 passes. The qualification rule selected 16\,mm as the candidate. On the 128 fresh paired contacts it passed all 128 and its parent passed 28. The lower bound was 0.565, so the experiment used the 16\,mm stroke for subsequent Y presses at C.

Reverting the Y stroke to 12\,mm on the original 144 boards reduced Y deliveries from 632 to 118. As capacity became available, X deliveries rose from 618 to 791, leaving 909 accepted parts across the two products. The contact test measures one skill in isolation, while the production totals also reflect its effects on other orders.

\section{Discussion and Conclusion}\label{sec:limits}
The fixed-trigger comparison identifies the effect of dispatch under the tested workload. Reducing calibration requests is a separate outcome: it did not increase aggregate delivery under rollout and did not preserve every part's outcome. The fresh-board comparison does not establish either an advantage for the detailed sensing allowance or equivalence with the uniform allowance.

Counting on-time parts first in Eq.~\eqref{eq:roll} gives no per-product service guarantee. Family-first completed slightly more orders on the original boards despite delivering fewer parts, and the distribution of gains across products changed on the new boards: X gained 52 and Y broke even relative to EDD at 7\,mm. Limiting the line to one active station left 242 of 1,728 parts on time under the original arrivals. The serial replication instead gives each part its own time budget and does not measure shared-cell capacity.

The study uses two recipes, disjoint workspaces and one arrival generator. It does not compare with a rolling-horizon optimizer under a matched compute budget or charge inference, communication and external release latency to deadlines. The timing measurements therefore characterize the tested implementation, not real-time schedulability. The stroke study qualifies a single offline parameter; it does not test online skill revision or replacement. The report checks exercise a software predicate, not recovery after a restart, independent evidence validation or physical safeguards. The second board set tests new draws, not transfer to a different workcell.

In a simulated mixed-production cell, moving dispatch from a deadline rule to a short rollout improved on-time delivery with the order input and sensing rule held fixed. A queue-aware sensing guard reduced requests relative to the same rollout with a fixed trigger, without increasing aggregate deliveries in that comparison. The evidence supports coordinating decisions after order release; it does not establish a hard real-time guarantee, autonomous skill evolution, or physical safety.

\section*{Data availability}
The order-board images, model responses, event traces and paired analyses are not included in the manuscript source archive. The results are reported in the figures and tables. The historical grid file is not used for these results.

\section*{Code availability}
The local research materials include \texttt{reproduce.py} and reproduction instructions; they are separate from the manuscript source archive. The standalone inspection check uses Python only. Full replay requires the recorded model responses and pinned PyRUA-Lean and Bayesian-RUA dependencies; fresh inference also requires the model weights and inference environment. The manuscript does not link to a complete public reproduction package.

\onecolumn
\appendix
\section*{Supplementary Material}
\section{Comparison with Related Systems}
Table~\ref{tab:related} separates the capabilities that motivate CellRUA from the components used in the implementation. The starred entries identify partial code reuse, not end-to-end baseline evaluations.
\relatedtable

\section{Factory Integration Interfaces}\label{sec:integration}
Table~\ref{tab:stand} shows where an Industry 4.0 installation could obtain the order and equipment records. The controller remains responsible for checking the installed setup. These are design mappings, not deployment results.
\factorydetails
\end{document}